\documentclass[10pt,twocolumn,letterpaper]{article}

\usepackage[pagenumbers]{paperstyle}

\usepackage{multirow}
\usepackage{array}
\usepackage{placeins}
\usepackage{microtype}
\usepackage{xspace}

\graphicspath{{figures/}}

\newcommand{\code}[1]{\texttt{\small #1}}
\newcommand{\faint}{FAINT\xspace}
\newcommand{\vratio}{v_{\mathrm{ratio}}}

\makeatletter
\patchcmd{\NAT@citexnum}{--}{-}{}{\PackageError{manuscript}{Citation range patch failed}{Check natbib's numerical citation macro.}}
\makeatother



\usepackage{longtable}
\usepackage{tabularx}

\definecolor{linkblue}{rgb}{0.21,0.49,0.74}
\usepackage[pagebackref,breaklinks,colorlinks,allcolors=linkblue]{hyperref}
\hypersetup{pdftitle={FAINT: A Factor-Controlled Video Generator and Dataset for Infrared Small-Target Detection},
            pdfauthor={Hrishikesh Singh, Aarti Sharma, Millie Pant}}

\title{FAINT: A Factor-Controlled Video Generator and Dataset\\
       for Infrared Small-Target Detection}

\author{Hrishikesh Singh$^{1,*}$\qquad Aarti Sharma$^{1,*}$\qquad Millie Pant$^{1,2}$\\[0.6em]
{\normalsize $^{1}$Department of Applied Mathematics and Scientific Computing,}\\
{\normalsize Indian Institute of Technology Roorkee, Roorkee, India}\\[0.3em]
{\normalsize $^{2}$Mehta Family School of Data Science and Artificial Intelligence,}\\
{\normalsize Indian Institute of Technology Roorkee, Roorkee, India}\\[0.3em]
{\small $^{*}$Equal contribution}}

\begin{document}
\raggedbottom
\twocolumn[{%
\renewcommand\twocolumn[1][]{#1}%
\maketitle
\begin{center}
\centering
\includegraphics[width=\textwidth]{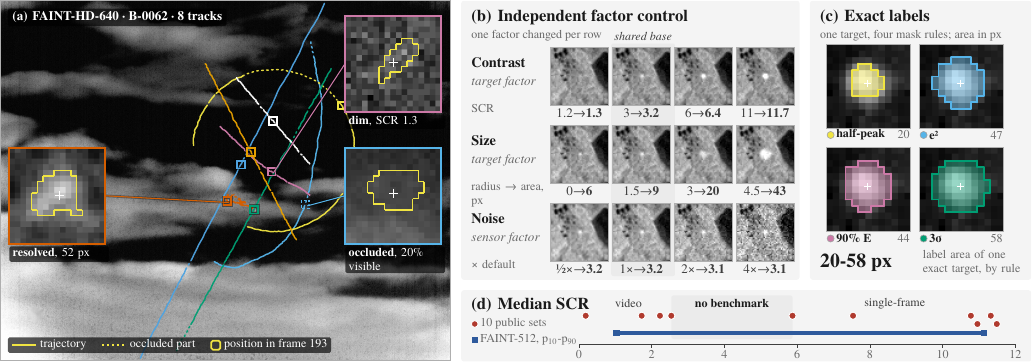}
\vspace{-1.2em}
\captionof{figure}{\textbf{Controlled generation and explicit annotations in \faint.}
(a)~A \faint-HD-640 frame with eight target trajectories. Dotted segments indicate
occlusion and squares mark current positions. The enlarged crops show a dim target
(SCR~$1.3$), a target at $20\%$ visibility, and a resolved target with a $52$-pixel
half-peak mask. Crosses mark sub-pixel centres.
(b)~The same \faint-512 scene rendered while varying contrast, source size or noise.
Background, position and underlying noise draw are held fixed. Each crop reports the
requested and realised values.
(c)~Four annotation rules applied to one target produce areas of $20$-$58$ pixels.
(d)~Median SCR for the ten datasets in \cref{tab:comparison}, measured using
\cref{eq:scr}. Their medians leave a gap from $2.54$ to $5.87$, within the
$p_{10}$-$p_{90}$ range of \faint-512.}
\label{fig:teaser}
\vspace{0.6em}
\end{center}
}]

\begin{abstract}
Understanding why an infrared small-target detector fails requires separating the
effects of target contrast, size, motion, background and sensor noise. These conditions
vary together in existing benchmarks, and most are absent from their annotations.
We introduce \faint, a configurable generator of infrared small-target video with
sub-pixel target states, multiple mask conventions and per-frame records of the
generation settings and measured output. It combines pixel-integrated target models
with target-cleaned real backgrounds and solves target amplitude for a requested local
contrast. The model is calibrated to apparent signatures in the available 8-bit imagery.
Across the tested sensor-noise sweeps, median realised contrast remains within $2\%$ of the
request. Comparisons with real data assess contrast, peak signal-to-noise ratio and
area separately for point and resolved targets. Five reproducible corpora provide
$465{,}474$ frames for evaluation and training. Using these data, we find that changing
the mask convention alone causes $94.5\%$ of predictions that exactly match one rule
to fall below intersection-over-union $0.5$ under another. Three-seed DNANet experiments
also show that the preferred synthetic training distribution depends on the real test
set. Restricting \faint to bright targets raises mean recall on IRSTD-1k and NUAA-SIRST,
while the full range performs better on point-dominated IRDST-real. Pre-training
improves low-label NUAA-SIRST scores and reduces IRSTD-1k recall and mIoU.
For temporal detection, training the public 40-frame DeepPro-Plus on \faint improves
zero-shot TSIRMT detection probability from $0.655$ to $0.832$ and reduces false-alarm
pixels by $21.9\times$ relative to NUDT-MIRSDT training. These experiments show how
controlled generation can help interpret annotation effects and training-data choices
in IRST evaluation.
\end{abstract}

\section{Introduction}
\label{sec:intro}

Infrared small-target (IRST) detection localises objects that occupy a few pixels
against backgrounds such as clouds, terrain and sea. Detectors address this task
through feature aggregation, scale handling, noise suppression and temporal modelling
\cite{dai2021acm,li2022dnanet,zhang2022isnet,liu2024mshnet,li2023dtum}.
Evaluating these design choices requires knowing which conditions cause an error.
A missed target, for example, may have low contrast, a small apparent extent, or motion
similar to the surrounding clutter. In a real sequence these conditions change together,
and benchmark annotations rarely describe them. An aggregate detection score therefore
offers limited evidence about the cause of a failure.

The composition of current benchmarks further complicates this interpretation.
Our measurements with a common signal-to-clutter ratio (SCR) definition show higher
target contrast in real single-frame datasets than in real video datasets. The apparent
optics differ as well. Fitted point-spread function (PSF) widths are larger in IRDST-real
than in IRSTD-1k or NUAA-SIRST, with non-overlapping confidence intervals between those
groups. Annotation rules add another source of variation. Some datasets use pixel
masks and others use boxes, and even pixel masks can include different amounts of the
same target. A controlled study needs to account for these differences when constructing
its images and interpreting its scores.

We develop \faint to generate video in which these conditions can be specified and
examined individually (\cref{fig:teaser}). Users set target contrast, source extent,
optical blur, appearance, target and camera motion, occlusion, and sensor effects.
These settings form the factor vector. For each frame, the generator stores this
vector, sub-pixel target state, spatial
annotations and measurements of the rendered output. This distinction between requested
and realised values is important. Noise, occlusion and quantisation can all change the
contrast that remains in an image, even when the generation setting is fixed.

The generator renders pixel-integrated target footprints over real infrared frames
whose annotated targets have been removed. It solves the target amplitude against the
local background and the deterministic sensor state, then applies the sensor chain to
the composite image. This keeps contrast controlled as sensor factors vary, with median
deviations within $2\%$ in the tested sweeps. Calibration uses apparent target
statistics measured from the available 8-bit imagery. Separate comparisons with real
point-target and resolved-target datasets establish the range of agreement for each
regime. The accompanying factor records allow users to generate further corpora with
different settings and analyse them in the same way.

We use \faint for an annotation study and a synthetic-to-real transfer study.
In the annotation study, the image and prediction are fixed while the mask rule changes.
A prediction that exactly matches the half-peak rule falls below an
intersection-over-union (IoU) threshold of $0.5$ on $94.5\%$ of frames when evaluated
against the $e^{-2}$ rule. Target-level detection is unchanged across the three
geometric rules tested, which retain the same targets. In the transfer study, training
budget and evaluation are fixed while the synthetic source changes. DNANet trained
on the full \faint range has the highest recall among its tested slices on
point-dominated IRDST-real. Restricting the source to bright targets raises mean recall
on IRSTD-1k and NUAA-SIRST. Pre-training also has different outcomes in the two
low-label settings. A separate three-seed comparison with the public 40-frame
DeepPro-Plus finds higher recall and fewer false-alarm pixels on TSIRMT after
\faint training than after NUDT-MIRSDT training.

The paper makes three contributions.
\begin{itemize}[leftmargin=*,itemsep=1pt,topsep=2pt]
\item A configurable IRST video generator with per-frame factor records, sub-pixel
target states, five spatial annotation representations and tracking identities.
\item Validation of contrast control under sensor sweeps and of target statistics
against real datasets with corresponding point or resolved targets.
\item Experiments quantifying the effect of mask convention on IoU and the dependence
of synthetic-to-real transfer on the training distribution, test set and detector protocol.
\end{itemize}

\section{Related Work}
\label{sec:related}

\paragraph{IRST detectors and benchmarks.}
Single-frame detectors
\cite{dai2021acm,li2022dnanet,zhang2022isnet,wu2023uiunet,liu2024mshnet,zhang2025saist,yuan2026nsfpn}
and multi-frame detectors \cite{li2023dtum,huang2024lmaformer,li2026deeppro,duan2026chal}
are evaluated on benchmarks with pixel masks
\cite{dai2021acm,li2022dnanet,zhang2022isnet} or sequence annotations in the form of masks,
boxes and points \cite{sun2023irdst,li2023dtum,hui2020airground,jiang2021antiuav,chen2024dmist}.
WideIRSTD pools several existing datasets \cite{wideirstd2024}.
Pang \etal \cite{pang2025rethinking} examine inconsistencies between pixel- and
target-level metrics and the limits of single-dataset testing. Their hybrid metric,
error analysis and cross-dataset protocol improve the interpretation of detector
scores. \faint complements such evaluation methods by providing data with recorded
conditions that can be varied during generation.

\paragraph{Synthetic infrared data.}
NUDT-SIRST composites targets onto backgrounds \cite{li2022dnanet}, and IRDST includes
a simulated subset \cite{sun2023irdst}. NUDT-MIRSDT and DMIST generate moving targets
over real or generated scenes \cite{li2023dtum,chen2024dmist}. IRSatVideo-LEO provides
semi-simulated satellite video and a toolbox that controls target appearance, trajectory
and intensity \cite{ying2025irsatvideo}. SIRST-5K models sensor noise and generates
negative samples for training \cite{lu2024sirst5k}, while Diff-Mosaic uses a diffusion
prior for data augmentation \cite{shi2024diffmosaic}. Our work focuses on specifying
contrast against the local background, verifying it after rendering, and preserving
the factor settings and output measurements alongside the annotations.

\paragraph{Controlled synthetic evaluation.}
ImageNet-C evaluates corruption severity \cite{hendrycks2019imagenetc}.
CLEVR, Kubric and SI-Score generate images with known scene or object parameters
\cite{johnson2017clevr,greff2022kubric,djolonga2021siscore}, and PUG provides
semantically controllable rendering \cite{bordes2023pug}. Synthetic datasets also
provide dense ground truth for optical flow \cite{mayer2016flownet}, driving
\cite{richter2016playing,dosovitskiy2017carla}, human pose and shape
\cite{black2023bedlam}, and pedestrian tracking \cite{fabbri2021motsynth}.
\faint brings this approach to IRST evaluation, where the public imagery supports
calibration of apparent image statistics. We assess both the fidelity of the requested
controls and agreement with those measured statistics.

\paragraph{Annotation and provenance.}
Annotation form affects supervision, as illustrated by LESPS, which learns masks
from point labels \cite{ying2023lesps}. For small infrared targets, the rule defining
a mask's extent can also affect evaluation. \faint provides several representations
of each rendered target so that this effect can be measured directly.
Prior work on duplicate detection \cite{barz2020cifair,manku2007duplicates} and dataset
documentation \cite{gebru2021datasheets} motivates our content-hash checks,
background-based splits and data cards generated from the released files.

\section{Calibration from Real Infrared Data}
\label{sec:realdata}

We calibrate \faint using image properties that can be measured in the source
collections. \Cref{app:realdata} gives the measurement procedures.

\paragraph{Contrast.}
All frames examined across eight source collections are stored as 8-bit integers.
The collections provide no radiometric calibration, and their intensity ranges are
consistent with automatic gain control (AGC). These data support a model of apparent
target signatures. Absolute temperature and radiance would require additional sensor
calibration \cite{holst1998testing}.
We specify target brightness through local signal-to-clutter ratio,
\begin{equation}
\mathrm{SCR} = \frac{\mu_{\mathcal{T}}-\mu_{\mathcal{B}}}{\sigma_{\mathcal{B}}},
\label{eq:scr}
\end{equation}
where $\mathcal{T}$ is the annotated target region and $\mathcal{B}$ is a surrounding
background region. For \faint, $\mathcal{T}$ is the half-peak mask.
The background window is three times the target bounding box,
with a minimum five-pixel margin, excluding the target dilated by one pixel.
Replacing $\mu_{\mathcal{T}}$ with the maximum target intensity defines peak SNR.
SCR is invariant to a positive affine intensity rescaling before clipping or
quantisation, making it suitable for gain-controlled imagery. Its value still depends
on the annotation region. We retain that region's type in every dataset comparison.

\paragraph{Optical blur.}
We fit a pixel-integrated Gaussian PSF to $1{,}642$ isolated targets from three real
datasets. The median width is $0.976$\,px in NUAA-SIRST, $0.988$\,px in IRSTD-1k and
$1.111$\,px in IRDST-real. IRDST-real's confidence interval is disjoint from those of
the other two datasets. We therefore retain dataset-specific calibration presets and
allow widths to vary continuously over $0.7$-$1.5$\,px. Distribution shape provides
another check. In the synthetic comparator NUDT-SIRST, $47.6\%$ of fitted targets
fall in a single $0.1$\,px bin. The smoother real distributions motivate continuous
sampling of optical width.

\paragraph{Source identity.}
We identify exact duplicates by hashing decoded pixels. This is important for
near-uniform infrared skies, where perceptual similarity provides little separation
between distinct frames and re-encoded copies. In our controls, their high-similarity
scores differ by about $0.007$. The plate library records each source hash so that real
test frames used as backgrounds can be excluded from transfer evaluation
(\cref{sec:transfer}). A separate near-duplicate screen checks for reused scenes.

\section{The \faint Generator}
\label{sec:generator}

\begin{figure*}[t]
\centering
\includegraphics[width=\textwidth]{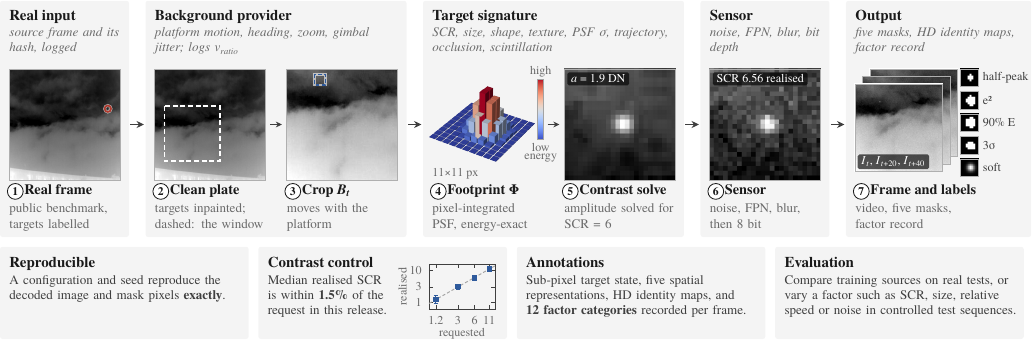}
\vspace{-1.4em}
\caption{\textbf{Image formation and annotation.} The stages follow one \faint-256
frame at requested SCR $6$. Annotated targets are removed from a source frame (1-2),
and a moving crop supplies the background $B_t$ (3). The generator constructs a
pixel-integrated target footprint (4) and solves its amplitude against the local
background and deterministic sensor state (5). The composite passes through the sensor
model (6), producing a frame with realised SCR $6.56$, masks and factor records (7).
The module headings list their input factors. The lower plot shows median realised SCR
and $p_{10}$-$p_{90}$ intervals over visible \faint-512 targets.}
\label{fig:pipeline}
\vspace{-0.6em}
\end{figure*}

Given a configuration and seed, \faint generates a sequence of frames
\begin{equation}
I_t = \mathcal{Q}_b\Big(\mathcal{S}_t\big[B_t+\textstyle\sum_k a_{k,t}\Phi_{k,t}\big]\Big),
\label{eq:forward}
\end{equation}
where $B_t$ is the background, $\Phi_{k,t}$ is target $k$'s unit-energy footprint,
$a_{k,t}$ is its amplitude, $\mathcal{S}_t$ represents sensor effects, and
$\mathcal{Q}_b$ quantises to $b$ bits. Targets are added before the sensor stage so
that sensor effects act on the full image. Unit-energy normalisation separates the
amount of target signal from its spatial distribution. We then choose amplitude
according to the contrast produced by that distribution. \Cref{fig:pipeline} shows
the construction, with further details in \cref{app:model}.

\subsection{Target footprint}
\label{sec:footprint}

\paragraph{Pixel integration.}
A detector pixel integrates signal over its area. For a Gaussian PSF of width $\sigma$
centred at sub-pixel position $(x,y)$, the fraction of energy collected by pixel $(m,n)$ is
\begin{equation}
\begin{aligned}
\Phi_\sigma(m,n) &= \phi(m;x)\,\phi(n;y),\\
\phi(m;x) &= \tfrac12\Big[\mathrm{erf}\tfrac{m+\frac12-x}{\sigma\sqrt2}
                        -\mathrm{erf}\tfrac{m-\frac12-x}{\sigma\sqrt2}\Big].
\end{aligned}
\label{eq:erf}
\end{equation}
The analytic integral preserves total energy as the target moves across the pixel
grid. Centre-sampling a Gaussian introduces a phase-dependent energy error whose
leading one-dimensional term has amplitude $2\exp(-2\pi^2\sigma^2)$. This error is
negligible near the measured real PSF widths and grows for narrower kernels. We use
\cref{eq:erf} throughout the supported range to avoid motion-linked brightness ripple.

\paragraph{Resolved appearance.}
Resolved targets are represented by weighted emitting points within a source region
$\mathcal{R}$. Each point contributes a shifted copy of \cref{eq:erf}. Eight outlines
specify the region, and six emission patterns specify its internal texture.
Normalising the weights preserves unit energy to within $1.6\times10^{-6}$ across
all $48$ combinations. The same amplitude solver and annotation rules apply to every
appearance. Texture can still change the apparent area under a peak-relative mask,
so the source extent and mask area are recorded separately. Sources much smaller than
the PSF are rendered as points. \Cref{app:extended} gives the quadrature,
shape definitions and point-source threshold.

\subsection{Amplitude from requested contrast}
\label{sec:amplitude}

To obtain requested SCR $s$, we solve for the amplitude at the insertion site.
The target's blurred skirt extends into the background region used by \cref{eq:scr},
so increasing its amplitude also changes the measured background statistics.
Let $\bar\Phi_{\mathcal{T}}$ and $\bar\Phi_{\mathcal{B}}$ be mean footprint values in
the target and background regions, $s_\Phi$ the footprint's standard deviation in the
background region, and $\beta$ the background image's mean offset between the two
regions. We use the local contrast model
\begin{equation}
\widehat{\mathrm{SCR}}(a) =
\frac{\beta+a(\bar\Phi_{\mathcal{T}}-\bar\Phi_{\mathcal{B}})}
     {\sqrt{\sigma_B^2+a^2s_\Phi^2}},
\label{eq:solve}
\end{equation}
where $\sigma_B^2$ includes the background variance and the declared temporal-noise
variance. This model adds background and skirt variances in quadrature. Setting it
to $s$ gives a quadratic in $a$. In a controlled measurement at $s=20$, including the
skirt terms reduces realised-contrast bias from $-4.3\%$ to $-0.04\%$.
A degenerate quadratic or absent real root triggers a linear estimate. Unmeasurable
regions are flagged, and frame-edge cases use a carried or nearby solved amplitude,
with the choice recorded.

The background statistics are evaluated after applying the known fixed-pattern offsets,
gain non-uniformity and defective pixels. The amplitude is also corrected for the local
gain. These steps account for effects that a variance estimate from sensor settings
alone cannot capture. Temporal noise is drawn after the solve. We measure SCR again
on the final quantised frame, making its residual error available in the annotation.
The sensor-sweep results appear in \cref{sec:control}.

\subsection{Backgrounds and platform motion}
\label{sec:background}

We construct clean plates by inpainting annotated targets in real infrared frames
\cite{bertalmio2001navierstokes,telea2004inpaint}. Each repaired region is checked with
classical detectors \cite{tom1993tophat,chen2014lcm}. The checks pass for
$97.5$-$98.3\%$ of eligible repairs. Empty annotations are excluded because their
completeness cannot be established. After eligibility and repair checks, $4{,}567$
of $15{,}614$ candidate frames form the plate library. The selection procedure is
specified in \cref{app:plates}.

A crop moves over each plate under a similarity transform containing drift, heading,
roll, zoom and Ornstein-Uhlenbeck gimbal jitter \cite{uhlenbeck1930ou}.
The recorded transform lets us compute $\vratio$, the target's image speed divided
by the background's speed. Together with heading, this describes cases in which target
and clutter move similarly, a condition relevant to frame differencing. The surveyed
public datasets provide no platform-motion record. HD output magnifies plates by
$1.4$-$2.5\times$ within a single resampling operation, reducing pixel-scale
background structure by $76$-$96\%$. \Cref{app:tracking} details this
resampling effect.

\subsection{Target motion and brightness over time}
\label{sec:motion}

Targets follow continuous scene-coordinate trajectories from five path classes,
including straight lines and random walks. Crossings can be specified by a frame and
miss distance. Each target retains its identity and state when it leaves the image,
with an \code{off\_frame} record. Its amplitude varies as
$a_{k,t}=a_{k,t}^\star f_{k,t}$, where $a_{k,t}^\star$ is the full-brightness solved amplitude
and the logged factor $f_{k,t}$ combines ramped occlusion, Ornstein-Uhlenbeck
scintillation and optional aspect changes. The requested SCR describes full brightness.
The realised measurement captures the attenuation. At a request of $8.0$, for example,
visible frames measure SCR $7.96$ and occluded frames $2.44$.

\subsection{Sensor effects and reproducibility}
\label{sec:sensor}

The image-formation model supports motion blur, fixed row and column offsets, gain
non-uniformity, stuck and hot pixels, temporal noise, optional AGC, and quantisation.
Fixed-pattern offsets are sampled once per sequence, while temporal noise is redrawn
per frame. These are separate settings because their temporal behaviour differs.
At matched power, five times more fixed-pattern noise remains after frame averaging
in our test. All random draws derive from one root seed through hierarchical hashing.
A configuration and seed therefore specify a corpus reproducibly. Regeneration across
two tested software environments reproduces the decoded image and mask pixels exactly
(\cref{app:repro}).

\section{Corpora and Annotations}
\label{sec:corpora}

\begin{table*}[t]
\centering
\footnotesize
\setlength{\tabcolsep}{3.7pt}
\caption{\textbf{Public benchmarks and the five \faint corpora.} Public-dataset
SCR and area are medians measured using the annotated regions and \cref{eq:scr}.
The annotation type is listed because it affects both measurements. Frame counts
refer to the measured collection, including subsets marked $^\ddagger$.
$^\dagger$ indicates synthetic or semi-synthetic data. The \faint medians are for
\faint-512, whose $p_{10}$-$p_{90}$ ranges are SCR $1.03$-$11.14$ and area
$5$-$41$\,px. The 12 recorded factor categories cover contrast, size, PSF width,
shape, texture, occlusion, scintillation, platform motion, heading, sensor noise,
relative speed and detectability. The two HD corpora share target settings and differ
in their backgrounds. Bold identifies \faint entries.}
\label{tab:comparison}
\label{tab:corpora}
\begin{tabular}{@{}lllrrrlc@{}}
\toprule
dataset & kind & frame size / design & frames & SCR & area (px) & annotation & factors \\
\midrule
NUAA-SIRST \cite{dai2021acm}                 & single &     & $427$      & $11.32$ & $20$  & mask & 0 \\
NUDT-SIRST$^\dagger$ \cite{li2022dnanet}     & single &     & $1{,}327$  & $7.53$  & $20$  & mask & 0 \\
IRSTD-1k \cite{zhang2022isnet}               & single &     & $1{,}001$  & $10.77$ & $31$  & mask & 0 \\
IRST640                                      & single &     & $1{,}024$  & $5.87$  & $27$  & mask & 0 \\
WideIRSTD \cite{wideirstd2024}               & single & pool of several sets & $9{,}000$  & $11.49$ & $19$  & mask & 0 \\
IRDST-real \cite{sun2023irdst}               & single & video frames, shuffled & $40{,}653$ & $10.95$ & $7$   & mask & 0 \\
NUDT-MIRSDT$^\dagger$ \cite{li2023dtum}      & video  & subset$^\ddagger$ & $3{,}100$  & $2.54$  & $34$  & mask & 0 \\
TSIRMT \cite{huang2024lmaformer}             & video  &     & $20{,}000$ & $2.23$  & $36$  & mask & 0 \\
Air-ground \cite{fu2022airground}         & video  &     & $21{,}750$ & $1.72$  & $180$ & box  & 0 \\
DMIST$^\dagger$ \cite{chen2024dmist}         & video  & subset$^\ddagger$ & $18{,}572$ & $0.18$  & $36$  & fixed-size boxes & 0 \\
\midrule
\textbf{\boldmath \faint-256} & \textbf{\boldmath video, 1 target} & \textbf{\boldmath $256^2$; swept SCR $\times$ source size} & \textbf{\boldmath $38{,}400$} & \textbf{\boldmath -} & \textbf{\boldmath -} & \textbf{\boldmath 5 masks} & \textbf{\boldmath 12} \\
\textbf{\boldmath \faint-512} & \textbf{\boldmath video, 1 target} & \textbf{\boldmath $512^2$; swept SCR $\times$ source size} & \textbf{\boldmath $38{,}400$} & \textbf{\boldmath $3.72$} & \textbf{\boldmath $17$} & \textbf{\boldmath 5 masks} & \textbf{\boldmath 12} \\
\textbf{\boldmath \faint-Shapes} & \textbf{\boldmath video, 1 target} & \textbf{\boldmath $256^2$; swept outline $\times$ texture} & \textbf{\boldmath $38{,}400$} & \textbf{\boldmath -} & \textbf{\boldmath -} & \textbf{\boldmath 5 masks} & \textbf{\boldmath 12} \\
\textbf{\boldmath \faint-HD-640} & \textbf{\boldmath video, 2-8 targets} & \textbf{\boldmath $1280\!\times\!1024$; sampled, IRST640 plates} & \textbf{\boldmath $175{,}137$} & \textbf{\boldmath -} & \textbf{\boldmath -} & \textbf{\boldmath 5 masks + 2 ID maps} & \textbf{\boldmath 12} \\
\textbf{\boldmath \faint-HD-Sky} & \textbf{\boldmath video, 2-8 targets} & \textbf{\boldmath $1280\!\times\!1024$; sampled, sky-balanced} & \textbf{\boldmath $175{,}137$} & \textbf{\boldmath -} & \textbf{\boldmath -} & \textbf{\boldmath 5 masks + 2 ID maps} & \textbf{\boldmath 12} \\
\midrule
\textbf{\boldmath \faint total} &  &  & \textbf{\boldmath $465{,}474$} &  &  &  &  \\
\bottomrule
\end{tabular}
\vspace{-0.6em}
\end{table*}

\begin{figure*}[t]
\centering
\includegraphics[width=\textwidth]{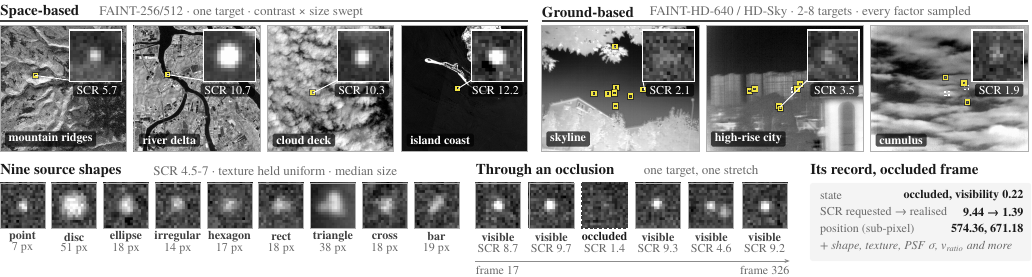}
\vspace{-1.4em}
\caption{\textbf{Examples from the released corpora.} The upper row shows seven scene
types from \faint-512, \faint-HD-640 and \faint-HD-Sky. Squares mark target positions,
with dashed outlines for occluded targets. One target per scene is enlarged and its
realised SCR is reported. The lower row shows the nine source shapes, one target over
an occlusion at a common display stretch, and an excerpt of its per-frame record.
The shape examples use uniform texture and have realised SCR between $4.5$ and $7$.}
\label{fig:glance}
\vspace{-0.6em}
\end{figure*}

\paragraph{Corpus design.}
The five corpora in \cref{tab:comparison} contain $465{,}474$ frames in total.
\faint-256 and \faint-512 each contain one target per sequence on a balanced
$4\times4$ grid of requested SCR ($1.2$, $3$, $6$, $11$) and source radius
($0$, $1.5$, $3$, $4.5$\,px), with eight sequences per cell.
\faint-Shapes varies outline and texture. The two HD corpora sample target properties
and contain two to eight targets per sequence at $1280\times1024$ resolution.
Each has $2{,}591$ tracks over $300$-$400$-frame sequences, including $2{,}903$
occlusions and $433$ field-of-view exits. Requested SCR is below $4$ for $65\%$
of targets. \Cref{fig:glance} illustrates the scene and appearance range. Corpus
configurations are documented in \cref{app:corpora}.

\paragraph{Per-frame records.}
Each target has a JSON record containing sub-pixel position and velocity, visibility
state, brightness factor $f_{k,t}$, relative speed $\vratio$, requested and realised
SCR, and the generation factors. Background provenance includes the source dataset,
frame and content hash. The \code{detectable} flag applies declared realised- and
expected-contrast floors to identify frames with sufficient rendered signal under
that criterion. Presence and detectability can therefore be analysed separately,
including during an occlusion.

\paragraph{Spatial annotations.}
Four binary masks are derived from each target layer.
The \code{half\_peak} and \code{e2} rules retain pixels at or above half and
$e^{-2}$ of the peak, respectively. The \code{energy90} rule selects the smallest
set containing $90\%$ of the energy. The \code{sigma3} rule retains pixels whose
target contribution is at least three noise standard deviations.
A fifth representation, \code{soft}, stores the scaled footprint at 16 bits.
These rules make annotation extent an explicit choice, whose effect on evaluation
is measured in \cref{sec:convention}.

\paragraph{Tracking annotations.}
HD frames carry an amodal identity map with targets at their full extent through
occlusion and a visible identity map restricted to targets marked detectable.
These support tracking evaluation and detector training, respectively. Per-track
records continue through off-frame intervals, and MOTChallenge exports provide
boxes and identities. Rare crossings in the released HD corpora can erase a target's
raster identity pixels while its continuous state record persists.
\Cref{app:tracking} specifies these representations.

\paragraph{Splits and reuse.}
We split by background plate, since different sequences can crop the same source
image. The release validator checks that each plate belongs to one split.
Each corpus includes a data card generated from its files. Redistribution follows
the source licences. For sources that restrict derived-pixel redistribution,
configuration and seed provide a reproducible route for users with access to the
original data. The same interface supports further corpora with user-selected
factor settings.

\section{Validation}
\label{sec:validation}

We evaluate whether requested factors are realised in the saved images and how the
resulting target statistics compare with real data. All checks use the files written
by the generator, including their quantisation and annotations.

\subsection{Control accuracy}
\label{sec:control}

\paragraph{Contrast accuracy.}
Using the same profiler as for the real data, we measure systematic SCR error below
$0.7\%$ at every tested level from $0.5$ to $25$. Individual frames still vary because
of noise and 8-bit quantisation. On frames without brightness modulation, the median
ratio of realised to requested SCR is $0.998$. Occlusion and scintillation introduce
further variation, recorded through the per-frame brightness factor.

\paragraph{Sensor sweeps.}
Separate sweeps of temporal noise, fixed-pattern noise, gain non-uniformity and hot
pixels keep median realised SCR within $2\%$ of the request. Estimating sensor
variance from settings alone had produced shifts of $-11\%$, $-19\%$ and $-6\%$
for the last three effects. Evaluating the realised deterministic sensor state
(\cref{sec:amplitude}) removes most of that coupling, allowing these noise settings
to change at approximately fixed contrast.

\paragraph{Factor coverage.}
The $128$ sequences of the contrast-size grid realise all four levels of both
requested factors. The \faint-512 realised SCR distribution spans
$1.03$-$11.14$ between its 10th and 90th percentiles. This range includes the
$2.54$-$5.87$ band between dataset medians in \cref{fig:teaser}d.

\subsection{Agreement with real target statistics}
\label{sec:realism}

\begin{table}[t]
\centering
\footnotesize
\setlength{\tabcolsep}{3.6pt}
\caption{\textbf{Target-statistic agreement within each regime.} Values are the
fraction of the synthetic $p_{10}$-$p_{90}$ interval inside the corresponding real
interval. Point slices use IRDST-real and resolved slices use IRSTD-1k. A feature
passes at $0.5$ overlap. Area is measured from \faint's half-peak masks and the real
dataset's pixel masks.}
\label{tab:realism}
\begin{tabular}{@{}llcccc@{}}
\toprule
corpus & slice & SCR & peak SNR & area & passes \\
\midrule
\textbf{\boldmath \faint-512} & \textbf{\boldmath point ($r_{\mathrm{src}}{=}0$)} & \textbf{\boldmath 0.58} & \textbf{\boldmath 0.58} & \textbf{\boldmath 1.00} & \textbf{\boldmath 3/3} \\
\textbf{\boldmath \faint-512} & \textbf{\boldmath resolved ($r_{\mathrm{src}}{=}3$)} & \textbf{\boldmath 0.71} & \textbf{\boldmath 0.69} & \textbf{\boldmath 1.00} & \textbf{\boldmath 3/3} \\
\textbf{\boldmath \faint-256} & \textbf{\boldmath point} & \textbf{\boldmath 0.57} & \textbf{\boldmath 0.57} & \textbf{\boldmath 1.00} & \textbf{\boldmath 3/3} \\
\textbf{\boldmath \faint-Shapes} & \textbf{\boldmath resolved} & \textbf{\boldmath 0.89} & \textbf{\boldmath 0.62} & \textbf{\boldmath 1.00} & \textbf{\boldmath 3/3} \\
\bottomrule
\end{tabular}
\vspace{-0.8em}
\end{table}

We compare SCR, peak SNR and mask area separately for point and resolved targets.
The point reference is IRDST-real and the resolved reference is IRSTD-1k.
For each feature, the overlap score is the fraction of the synthetic
$p_{10}$-$p_{90}$ interval contained in the real interval. An overlap of at least
$0.5$ passes the declared check. All slices in \cref{tab:realism} pass the three
checks. The reference matters substantially. The same point-target slice has area
overlap $1.00$ with IRDST-real and $0.00$ with IRSTD-1k.

This interval test measures containment. For example, the resolved \faint-512 area
interval is $18$-$21$\,px, inside the much wider real interval of
$11$-$122$\,px. The synthetic point and resolved slices also have median SCR
$3.72$ and $3.80$, below their calibration references at $10.64$ and $10.42$.
The contrast sweep deliberately includes dim conditions alongside the bright
single-frame regime. Full percentiles are provided in
\cref{app:tier1}.

We also compare top-hat \cite{tom1993tophat} and local-contrast
\cite{chen2014lcm} detector responses within matched contrast bands and common target
regions. Synthetic-to-real median response ratios range from $0.51$ to $1.69$.
The residual differences provide a further measure of the appearance gap
(\cref{app:transfer}).

\section{Experiments}
\label{sec:experiments}

We first measure the effect of changing annotation while holding the image and
prediction fixed. We then compare synthetic training distributions under fixed
training and evaluation protocols, including zero-shot transfer and fine-tuning
with limited real labels.

\begin{table*}[t]
\centering
\footnotesize
\setlength{\tabcolsep}{4.0pt}
\caption{\textbf{Zero-shot transfer with matched training budgets.}
(a) DNANet trained on $1{,}000$ frames from each source and evaluated on three real
single-frame test sets. Entries are three-seed means, with standard deviations for
$P_d$. (b) The public 40-frame DeepPro-Plus trained on each video source and evaluated
on TSIRMT, reported as mean $\pm$ standard deviation over three seeds.
$P_d$ uses a three-pixel centroid tolerance. $F_a$ is the fraction of image pixels
in unmatched predicted regions. Predictions are thresholded at $0.5$.
Bold identifies \faint entries.}
\label{tab:transfer-learned}
\begin{tabular}{@{}l cc cc cc@{}}
\toprule
& \multicolumn{2}{c}{IRSTD-1k} & \multicolumn{2}{c}{NUAA-SIRST} & \multicolumn{2}{c}{IRDST-real} \\
\cmidrule(lr){2-3}\cmidrule(lr){4-5}\cmidrule(l){6-7}
training source & $P_d\uparrow$ & $F_a\downarrow$ & $P_d\uparrow$ & $F_a\downarrow$ & $P_d\uparrow$ & $F_a\downarrow$ \\
\midrule
NUDT-SIRST & $0.63{\scriptscriptstyle\pm}0.09$ & $8.9\!\times\!10^{-5}$ & $0.63{\scriptscriptstyle\pm}0.08$ & $2.6\!\times\!10^{-4}$ & $0.33{\scriptscriptstyle\pm}0.10$ & $2.3\!\times\!10^{-4}$ \\
IRDST-sim & $0.02{\scriptscriptstyle\pm}0.00$ & $1.5\!\times\!10^{-6}$ & $0.06{\scriptscriptstyle\pm}0.01$ & $9.6\!\times\!10^{-7}$ & $0.33{\scriptscriptstyle\pm}0.05$ & $9.9\!\times\!10^{-7}$ \\
\midrule
\textbf{\boldmath \faint{} (all)} & \textbf{\boldmath $0.37{\scriptscriptstyle\pm}0.01$} & \textbf{\boldmath $2.0\!\times\!10^{-6}$} & \textbf{\boldmath $0.59{\scriptscriptstyle\pm}0.02$} & \textbf{\boldmath $2.8\!\times\!10^{-6}$} & \textbf{\boldmath $0.69{\scriptscriptstyle\pm}0.06$} & \textbf{\boldmath $2.3\!\times\!10^{-6}$} \\
\textbf{\boldmath \faint{} bright, SCR $\ge8$} & \textbf{\boldmath $0.53{\scriptscriptstyle\pm}0.03$} & \textbf{\boldmath $7.0\!\times\!10^{-6}$} & \textbf{\boldmath $0.60{\scriptscriptstyle\pm}0.05$} & \textbf{\boldmath $1.0\!\times\!10^{-5}$} & \textbf{\boldmath $0.30{\scriptscriptstyle\pm}0.01$} & \textbf{\boldmath $5.3\!\times\!10^{-6}$} \\
\textbf{\boldmath \faint{} point, $r_{\rm src}=0$} & \textbf{\boldmath $0.27{\scriptscriptstyle\pm}0.01$} & \textbf{\boldmath $4.1\!\times\!10^{-6}$} & \textbf{\boldmath $0.35{\scriptscriptstyle\pm}0.07$} & \textbf{\boldmath $2.0\!\times\!10^{-6}$} & \textbf{\boldmath $0.54{\scriptscriptstyle\pm}0.03$} & \textbf{\boldmath $1.6\!\times\!10^{-6}$} \\
\bottomrule
\end{tabular}
\vspace{0.45em}

\textbf{(b) 40-frame DeepPro-Plus $\rightarrow$ TSIRMT video}\par\vspace{0.15em}
\begin{tabular}{@{}lccc@{}}
\toprule
training source & $P_d\uparrow$ & $F_a\downarrow$ & mIoU$\uparrow$ \\
\midrule
\textbf{\boldmath \faint{}} & \textbf{\boldmath 0.832{\scriptsize$\pm$}0.013} & \textbf{\boldmath 0.0114{\scriptsize$\pm$}0.0002} & \textbf{\boldmath 0.080{\scriptsize$\pm$}0.002} \\
NUDT-MIRSDT & 0.655{\scriptsize$\pm$}0.073 & 0.2495{\scriptsize$\pm$}0.0381 & 0.009{\scriptsize$\pm$}0.001 \\
 
\bottomrule
\end{tabular}
\vspace{-0.6em}
\end{table*}

\begin{table}[t]
\centering
\footnotesize
\setlength{\tabcolsep}{3.7pt}
\caption{\textbf{Fine-tuning with $10\%$ real labels.} DNANet trained on the same fixed real subset from random initialisation or after \faint pre-training. Values are means over three seeds. Bold identifies \faint initialisation.}
\label{tab:finetune-main}
\begin{tabular}{@{}llccc@{}}
\toprule
real set & initialisation & $P_d\uparrow$ & $F_a\downarrow$ & mIoU$\uparrow$ \\
\midrule
IRSTD-1k & random & $0.82$ & $1.9\!\times\!10^{-5}$ & $0.55$ \\
 & \textbf{\boldmath \faint} & \textbf{\boldmath $0.81$} & \textbf{\boldmath $1.5\!\times\!10^{-5}$} & \textbf{\boldmath $0.52$} \\
NUAA-SIRST & random & $0.86$ & $2.1\!\times\!10^{-4}$ & $0.49$ \\
 & \textbf{\boldmath \faint} & \textbf{\boldmath $0.88$} & \textbf{\boldmath $3.3\!\times\!10^{-5}$} & \textbf{\boldmath $0.66$} \\
\bottomrule
\end{tabular}
\vspace{-0.7em}
\end{table}

\subsection{Effect of annotation convention}
\label{sec:convention}

\begin{figure}[t]
\centering
\includegraphics[width=\linewidth]{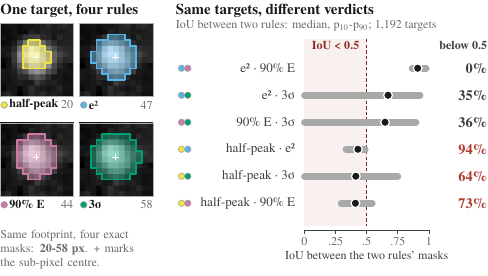}
\vspace{-1.5em}
\caption{\textbf{Annotation extent affects IoU.} Four binary rules applied to the
same \faint-512 target produce different areas (left). Pairwise mask IoU over
$1{,}192$ targets is shown as median and $p_{10}$-$p_{90}$ intervals (right).
Percentages give the share of targets for which a mask matching one rule exactly
scores below IoU $0.5$ against the other.}
\label{fig:convention}
\vspace{-0.9em}
\end{figure}

We use $1{,}192$ visible targets covering every contrast-size cell of \faint-512.
For each noise-free target layer, we derive \code{half\_peak}, \code{e2},
\code{energy90} and \code{sigma3} masks. Pairwise IoU measures the score received by
a prediction that matches one rule exactly when evaluated against another.
We also run a top-hat detector \cite{tom1993tophat} and measure target-level detection
probability $P_d$ under each rule at false-alarm rate $10^{-4}$.

A \code{half\_peak} prediction evaluated against \code{e2} scores below IoU $0.5$
on $94.5\%$ of frames, with median IoU $0.429$ (\cref{fig:convention}).
For targets of at most nine pixels, the median falls to $0.375$.
The top-hat detector's $P_d$ is $0.138$ under each of \code{half\_peak}, \code{e2}
and \code{energy90}. Under \code{sigma3}, it rises to $0.164$ because that rule
produces empty masks for $15.6\%$ of visible targets, mostly at low contrast.
Those targets leave the evaluation denominator. In this experiment, the geometric
mask rules change the pixel-level score while preserving target-level detection.
The noise-referenced rule also changes which targets are counted.

\subsection{Zero-shot transfer to real data}
\label{sec:transfer}

We train DNANet \cite{li2022dnanet} for $400$ epochs on $1{,}000$ frames from each
source using identical $256\times256$ crops, augmentation, Adam optimiser and
learning-rate schedule. The real test sets are IRSTD-1k, NUAA-SIRST and IRDST-real.
Each result averages three seeds. Test images use the training source's normalisation,
following BasicIRSTD. Content hashes exclude test frames used as plate sources, and
a near-duplicate screen checks for reused backgrounds. A predicted region detects a
target if their centroids are within three pixels. We report $P_d$ together with
$F_a$, the fraction of pixels in unmatched predicted regions, at threshold $0.5$.
A threshold sweep over saved, nearly binary probability maps gives disjoint
false-alarm ranges for some sources, preventing a matched-$F_a$ comparison over
that sweep. \Cref{app:detection} gives the schedule, screening results
and per-seed scores.

\Cref{tab:transfer-learned}a shows different recall-false-alarm trade-offs across
sources. NUDT-SIRST gives the highest $P_d$ on the two resolved-target benchmarks,
at false-alarm rates at least an order of magnitude above the \faint variants.
Within \faint, selecting requested SCR $\ge8$ raises $P_d$ from $0.37$ to $0.53$
on IRSTD-1k and from $0.59$ to $0.60$ on NUAA-SIRST, with higher $F_a$ in both cases.
On point-dominated IRDST-real, the same restriction lowers $P_d$ from $0.69$ to
$0.30$. The full-range source performs best among the tested \faint variants on
that test set by recall.

Factor slices also reduce the number of training scenes, so we compare them with
full-range controls restricted to the same scene count. The bright slice exceeds its
19-scene control in recall on IRSTD-1k and NUAA-SIRST. The point slice falls below
its 24-scene control on all three tests. These controls support a contrast-distribution
effect and show that restricting source size alone is insufficient to improve transfer.
MSHNet \cite{liu2024mshnet} also exhibits source-dependent transfer, but training
collapses on IRDST-sim and the point-only \faint source under the common Adam
protocol. These failures and all stable runs are included in
\cref{app:detection}.

\paragraph{Temporal detection.}
We train the public 40-frame DeepPro-Plus \cite{li2026deeppro} from scratch on either
\faint or NUDT-MIRSDT, keeping architecture, loss and update budget fixed.
Each run uses $32$ epochs of $800$ clips, with $128\times128$ crops and batch size
four. Evaluation uses all $6{,}000$ frames of the TSIRMT validation split at native
resolution. At threshold $0.5$, \faint training raises mean $P_d$ from $0.655$ to
$0.832$, reduces $F_a$ from $0.2495$ to $0.0114$, and raises mIoU from $0.009$ to
$0.080$ (\cref{tab:transfer-learned}b). The $21.9$-fold reduction in false-alarm
pixels and improved recall establish a source effect for this temporal model under
the stated protocol. Inference-window details and individual seeds are given in
\cref{app:deeppro}.

\subsection{Fine-tuning with limited real labels}

We fine-tune DNANet on a fixed random $10\%$ of each real training split,
using $80$ IRSTD-1k frames or $21$ NUAA-SIRST frames. The comparison uses identical
fine-tuning budgets from random initialisation and from \faint-pre-trained weights.
On NUAA-SIRST, pre-training raises mean mIoU from $0.49$ to $0.66$, raises $P_d$
from $0.86$ to $0.88$, and reduces $F_a$ from $2.1\times10^{-4}$ to
$3.3\times10^{-5}$ (\cref{tab:finetune-main}). On IRSTD-1k, $P_d$ and mIoU
slightly decrease, while $F_a$ also decreases. Full-label experiments give similar
IRSTD-1k performance with both initialisations and a small NUAA-SIRST gain after
pre-training (\cref{app:detection}). The value of this pre-training therefore
depends on the real dataset and available supervision in the tested settings.

\section{Conclusion}
\label{sec:conclusion}

We presented \faint, a configurable pipeline for infrared small-target video with
sub-pixel states, explicit mask rules and per-frame factor records. A configuration
and seed specify each corpus, while measurements of the rendered output verify the
requested controls. Users can regenerate the data under different conditions and
examine how those choices affect detector behaviour.

The experiments demonstrate the value of these controls. Scoring exact half-peak
masks against the $e^{-2}$ rule places $94.5\%$ below IoU $0.5$. Learned comparisons
show that source choices and pre-training benefits depend on the real test regime.
The DeepPro-Plus study also finds improved recall and fewer false alarms on TSIRMT
after \faint training under the reported protocol.

Current appearance checks cover contrast, peak SNR and area, and background motion
is obtained from still-image plates. Native-resolution video backgrounds and
additional temporal architectures would extend the evaluation to evolving scenes
and a broader range of detectors.

{
    \small
    \bibliographystyle{ieeenat_fullname}
    \bibliography{references}
}

\clearpage
\onecolumn
\appendix
\crefalias{section}{appendix}
\crefalias{subsection}{appendix}
\crefalias{subsubsection}{appendix}
\crefname{appendix}{Appendix}{Appendices}
\Crefname{appendix}{Appendix}{Appendices}
\renewcommand{\code}[1]{\texttt{#1}}
\graphicspath{{figures/}{supp/figures/}}
\setcounter{figure}{0}
\setcounter{table}{0}
\setcounter{equation}{0}
\renewcommand{\thefigure}{S\arabic{figure}}
\renewcommand{\thetable}{S\arabic{table}}
\renewcommand{\theequation}{S\arabic{equation}}
\renewcommand{\theHfigure}{S\arabic{figure}}
\renewcommand{\theHtable}{S\arabic{table}}
\renewcommand{\theHequation}{S\arabic{equation}}
\renewcommand{\topfraction}{0.92}
\renewcommand{\bottomfraction}{0.85}
\renewcommand{\textfraction}{0.06}
\renewcommand{\floatpagefraction}{0.72}
\setcounter{topnumber}{3}
\setcounter{bottomnumber}{2}
\setcounter{totalnumber}{5}

\begin{center}
{\Large\bfseries Supplementary Material}
\end{center}
\medskip
This supplementary material provides the image-formation details, corpus specifications
and experimental records supporting the main paper. The guide below maps each
supplementary topic cited in the main paper to its location here. Sections with lettered
numbers and figures, tables and equations prefixed by S belong to this supplementary
material; unprefixed numbers refer to the main paper.

\begin{table}[h]
\centering\small
\caption{Guide to the supplementary topics referenced in the main paper.}
\label{tab:map}
\begin{tabularx}{\linewidth}{@{}lp{6.9cm}X@{}}
\toprule
main-paper section & supplementary topic & location \\
\midrule
3 & Real-data calibration and duplicate audit & \ref{app:realdata} \\
4 & Image formation and contrast solver & \ref{app:model} \\
4.1 & Source appearance and quadrature & \ref{app:extended}, \ref{app:gallery} \\
4.3 & Clean-plate construction & \ref{app:plates} \\
4.3, 5 & HD construction and tracking annotations & \ref{app:tracking} \\
5 & Corpus specification and annotation fields & \ref{app:corpora} \\
6.2 & Distributional validation and full percentiles & \ref{app:tier1} \\
6.2 & Classical detector-response comparison & \ref{app:transfer} \\
7.2, 7.3 & Detector protocol, controls and seed results & \ref{app:detection} \\
7.2 & Temporal training, inference and seed results & \ref{app:deeppro} \\
\ref*{sec:sensor} & Reproducibility and evidence records & \ref{app:repro} \\
\bottomrule
\end{tabularx}
\end{table}

Public-dataset comparisons appear in Appendix~\ref{app:compare}, the full mask-convention
study in Appendix~\ref{app:e6}, and HD examples in Appendix~\ref{app:samples}. The tracking
benchmark in Appendix~\ref{app:trackbench} examines association and detection on the
released synthetic test split. Construction findings and scope are discussed in
Appendices~\ref{app:findings} and~\ref{app:impact}.

\section{Image Formation}
\label{app:model}

This appendix expands the generator described in Section~4 of the main paper.
Continuous coordinates $(x,y)$ are measured in pixels. Pixel $(m,n)$ is centred at
$(m,n)$ and spans $[m-\tfrac12,m+\tfrac12)\times[n-\tfrac12,n+\tfrac12)$.

\subsection{Forward model}
\begin{equation}
I_t=\mathcal{Q}_b\!\left(\mathcal{S}_t\left[B_t+\sum_k a_{k,t}\Phi_{k,t}\right]\right).
\label{eqa:forward}
\end{equation}
Here $B_t$ is the background, $\Phi_{k,t}$ is target $k$'s footprint, $a_{k,t}$
is its amplitude, $\mathcal{S}_t$ applies sensor effects, and $\mathcal{Q}_b$ clips
and quantises to $b$ bits. Targets enter before the sensor stage, so the same
operation acts on target and background. A fully captured footprint has unit energy
under the released full-fill pixel model. Its amplitude therefore controls total
signal, while its shape determines how that signal is distributed.

\subsection{Pixel-integrated point-spread function}
\label{app:psf}
For an isotropic Gaussian of width $\sigma$, the energy collected by a pixel is
\begin{equation}
\begin{aligned}
\Phi_\sigma(m,n;x,y)&=\phi_\sigma(m;x)\phi_\sigma(n;y),\\
\phi_\sigma(m;x)&=\frac12\left[
\operatorname{erf}\!\left(\frac{m+f/2-x}{\sigma\sqrt2}\right)
-\operatorname{erf}\!\left(\frac{m-f/2-x}{\sigma\sqrt2}\right)\right].
\end{aligned}
\label{eqa:erf}
\end{equation}
The active pixel width $f$ is expressed as a fraction of pixel pitch; the releases
use $f=1$. A smaller active width or a footprint clipped by the frame loses captured
energy. Numerical support is truncated at approximately five PSF standard deviations.

Centre-sampling a Gaussian instead of integrating it introduces a phase-dependent
error. By Poisson summation, its leading one-dimensional relative-energy term is
\begin{equation}
\varepsilon(\sigma,\delta)\simeq
2e^{-2\pi^2\sigma^2}\cos(2\pi\delta),
\label{eqa:ripple}
\end{equation}
where $\delta$ is sub-pixel phase. This creates brightness variation as a target
crosses the grid. The leading term exceeds $2^{-b}$ when
$\sigma<\sqrt{\ln(2^{b+1})/(2\pi^2)}$, approximately $0.6$\,px for eight bits.
It is negligible near the measured real widths of about one pixel. We retain the
integrated expression across the supported range, including narrower user settings.

\subsection{Resolved source shape and texture}
\label{app:extended}
A resolved source occupies a region $\mathcal{R}$ with non-negative emission
weights $w$. Its footprint is
\begin{equation}
\Phi(m,n)=\frac{\int_{\mathcal{R}}w(\boldsymbol\xi)
\Phi_\sigma(m,n;x+\xi_1,y+\xi_2)\,\mathrm{d}\boldsymbol\xi}
{\int_{\mathcal{R}}w(\boldsymbol\xi)\,\mathrm{d}\boldsymbol\xi}
\simeq\frac{\sum_{q=1}^{Q}w_q\Phi_\sigma(m,n;x+\xi_{q,1},y+\xi_{q,2})}
{\sum_{q=1}^{Q}w_q}.
\label{eqa:quadrature}
\end{equation}
Quadrature points follow an area-uniform sunflower spiral,
$r_q=\sqrt{(q-\tfrac12)/Q}$ and $\theta_q=(q-\tfrac12)\pi(3-\sqrt5)$.
The default requests 96 points, transformed for ellipses or selected by rejection
against other outlines. The normalisation uses the retained points. All outlines
lie within the unit disc before scaling
by source radius $r_{\mathrm{src}}$. This radius is an image-plane modelling
parameter in pixels, rather than a physical object dimension.

Normalising by $\sum_q w_q$ lets texture redistribute signal while preserving total
energy. Across the tested $48$ outline-texture combinations, the energy error is at
most $1.6\times10^{-6}$. The amplitude solver and mask definitions apply to every
combination; the resulting amplitude and peak-relative mask area can nevertheless
change with texture. Appendix~\ref{app:gallery} shows the appearance catalogue.

Sources with $r_{\mathrm{src}}\le0.15\sigma$ are rendered as points with uniform
texture. This is an assumed approximation for the unresolved regime. In the recorded
threshold test, switching representations changes the frame by $7.7\times10^{-4}$,
below the normalised eight-bit step $1/255$. This test does not establish a universal
error bound for every source shape or sensor setting.

\subsection{Contrast and amplitude}
\label{app:amplitude}
\paragraph{Measurement regions.}
For target region $\mathcal{T}$ and background region $\mathcal{B}$,
\begin{equation}
\mathrm{SCR}=\frac{\mu_{\mathcal{T}}-\mu_{\mathcal{B}}}{\sigma_{\mathcal{B}}},
\qquad
\mathrm{peak\ SNR}=\frac{\max_{\mathcal{T}}I-\mu_{\mathcal{B}}}{\sigma_{\mathcal{B}}}.
\label{eqa:scr}
\end{equation}
The background window is centred on the mask centroid. Each dimension is the larger
of three times the target-box dimension and that dimension plus a five-pixel margin
on each side. The target dilated by one pixel is excluded. Windows are clipped to
the image; empty target regions, fewer than $16$ background pixels, and zero
background variance make the measurement undefined. Such cases are logged as
unmeasurable. For \faint, $\mathcal{T}$ is the half-peak mask. Public measurements
use the supplied pixel mask or box, or a radius-two disc for point annotations.
The annotation type accompanies each comparison because it changes the statistic.

\paragraph{Local contrast model.}
Let $P$ denote the background after deterministic sensor effects, $\beta$ its mean
offset between $\mathcal{T}$ and $\mathcal{B}$, and
$d=\bar\Phi_{\mathcal{T}}-\bar\Phi_{\mathcal{B}}$. The target skirt contributes
standard deviation $s_\Phi$ within $\mathcal{B}$. The solver uses
\begin{equation}
\widehat{\mathrm{SCR}}(a)=\frac{\beta+ad}{\sqrt{\sigma_B^2+a^2s_\Phi^2}},
\label{eqa:solve}
\end{equation}
where $\sigma_B^2$ includes the measured background variance and declared temporal
noise variance. This local model adds variances in quadrature; it omits the spatial
covariance between background and target skirt. The equality is therefore a model
for selecting amplitude, rather than an exact identity for every composite image.

Setting Equation~\eqref{eqa:solve} to requested contrast $s$ gives
\begin{equation}
(d^2-s^2s_\Phi^2)a^2+2\beta d\,a+\beta^2-s^2\sigma_B^2=0.
\label{eqa:quadratic}
\end{equation}
The solver retains roots with the requested contrast sign and selects the one nearest
the linear estimate $a_0=(s\sigma_B-\beta)/d$. A degenerate quadratic, negative
discriminant or absence of a sign-compatible root triggers $a_0$. Undefined regions
or a degenerate footprint are flagged separately. Frame-edge cases reuse the track's
last solved amplitude or solve at a nearby measurable position; the record identifies
the choice in \code{amplitude\_source}.

The deterministic sensor state includes fixed-pattern offsets, gain non-uniformity
and defective pixels. The amplitude is corrected for local gain. Temporal noise is
drawn after solving, so its particular realisation does not determine the target
amplitude. SCR is then measured on the final quantised image. In the controlled
test at $s=20$, including target-skirt terms reduces mean bias from $-4.3\%$ to
$-0.04\%$. The separate sensor sweeps keep median realised contrast within $2\%$
of the request, compared with shifts of $-11\%$, $-19\%$ and $-6\%$ when those
deterministic effects were estimated from settings alone.

\subsection{Target and platform motion}
\label{app:motion}
A scene-coordinate trajectory $\mathbf{x}_k(t)$ is mapped into the image by
\begin{equation}
\mathbf{u}_{k,t}=T_t(\mathbf{x}_k(t)),\qquad
T_t=\operatorname{Sim}(\theta_t,z_t,\mathbf{d}_t+\boldsymbol\eta_t).
\end{equation}
Here $\theta_t$ is roll, $z_t$ zoom, $\mathbf{d}_t$ commanded drift, and
$\boldsymbol\eta_t$ gimbal jitter. Each jitter component follows
\begin{equation}
\eta_{t+1}=e^{-1/\tau}\eta_t+\epsilon_t\sqrt{1-e^{-2/\tau}},
\qquad \epsilon_t\sim\mathcal{N}(0,\varrho^2).
\end{equation}
This parameterisation separates stationary RMS $\varrho$ from correlation time
$\tau$. Five trajectory classes support straight motion, turns, manoeuvres, hovering
and random walks. Prescribed crossings specify a frame and miss distance.

The recorded relative-speed statistic is
\begin{equation}
\vratio=\frac{\|\mathbf{u}_{k,t+1}-\mathbf{u}_{k,t}\|}
{\|T_{t+1}(\mathbf{c})-T_t(\mathbf{c})\|},
\end{equation}
for a scene-fixed reference point $\mathbf{c}$. The scalar ratio describes relative
speed; heading is also needed to establish whether target and background move
together. Equal speeds alone do not imply equal motion vectors. The surveyed public
benchmarks provide no corresponding platform-transform record.

\subsection{Brightness modulation}
The full-brightness amplitude $a_{k,t}^{\star}$ is multiplied by
\begin{equation}
a_{k,t}=a_{k,t}^{\star}f_{k,t},\qquad
f_{k,t}=\operatorname{clip}_{[0.03,1.6]}
\left[(1-\lambda c_{k,t})(1+\zeta_{k,t})
(1+\gamma\sin(2\pi t/T_\gamma+\varphi))\right].
\label{eqa:modulation}
\end{equation}
The ramped Markov state $c_{k,t}\in[0,1]$ controls occlusion, an OU process
$\zeta_{k,t}$ supplies scintillation, and the optional sinusoid models aspect-related
variation. These are apparent-image effects. Requested SCR denotes full brightness;
realised SCR records the attenuated result. Dividing the logged amplitude by
$f_{k,t}$ recovers the nominal amplitude, but does not undo clipping, quantisation
or noise in the saved image.

\subsection{Sensor effects}
\label{app:sensor}
The sensor stage applies motion blur over the exposure fraction, fixed row and column
offsets, smooth gain non-uniformity, stuck and hot pixels, temporal noise and optional
AGC, followed by quantisation. Fixed-pattern draws persist through a sequence;
temporal noise is redrawn per frame. In the recorded matched-power averaging test,
five times more fixed-pattern noise remains than temporal noise. This result is
specific to that test's averaging window and settings.

\subsection{Mask definitions}
\label{app:masks}
For a non-negative noise-free target layer $L=a\Phi$, the four binary masks are
\begin{align*}
\mathcal{M}_{\mathrm{half}}&=\{\mathbf{p}:L(\mathbf{p})\ge\tfrac12\max L\}, &
\mathcal{M}_{e^2}&=\{\mathbf{p}:L(\mathbf{p})\ge e^{-2}\max L\},\\
\mathcal{M}_{90}&=\underset{\mathcal M}{\arg\min}\,|\mathcal M|
\quad\text{s.t. }\sum_{\mathcal M}L\ge0.9\sum L, &
\mathcal{M}_{3\sigma}&=\{\mathbf{p}:L(\mathbf{p})\ge3\sigma_{\mathrm{noise}}\}.
\end{align*}
Zero-energy layers produce empty masks. The soft mask stores $L/\max L$ at 16 bits.
The first three binary masks are invariant to positive amplitude scaling of a fixed
footprint. The fourth depends on the noise reference and can become empty for dim
targets. Texture can change all spatial contours, although the energy-based area
varied less than peak-relative area in our appearance sweep.

\subsection{Classical probes and deterministic generation}
\label{app:metrics}
Classical probes include top-hat \cite{tom1993tophat}, local contrast
\cite{chen2014lcm}, max-mean \cite{deshpande1999maxmean} and the infrared patch-image
model \cite{gao2013ipi}. Each comparison uses the same implementation on synthetic
and real inputs.

Random streams derive from a root seed by hierarchical hashing,
$\operatorname{seed}(\mathrm{path})=H(\operatorname{seed}_0\Vert\mathrm{path})$.
Sequence, background, target and sensor streams have distinct paths. Adding a sibling
stream therefore does not consume another stream's draws. Reproduction also requires
the source plates and compatible generator settings; Appendix~\ref{app:repro}
reports the environments in which decoded-pixel equality was checked.

\FloatBarrier
\section{Real-Data Calibration and Source Audit}
\label{app:realdata}

The measurements in this appendix support Section~3 of the main paper. The same
profiling definitions are used across datasets, with annotation type retained in
each comparison.

\subsection{Available intensity information}
Frames examined in WideIRSTD, IRST640, NUDT-MIRSDT, TSIRMT, semi-synthetic-moving,
IRSTD-1k, NUAA-SIRST and NUDT-SIRST decode to unsigned eight-bit intensities.
No collection provides the metadata needed to recover radiometric calibration.
Temperature and radiance are therefore unknown. Calibration is limited to apparent
image properties such as local contrast and fitted blur width.

\subsection{PSF fits by dataset}
We fit a pixel-integrated Gaussian plus a local background plane in a $15\times15$
window. Eligible targets have annotated area at most nine pixels, no neighbouring
target within $20$\,px, and a complete fitting window. Fits require peak SNR at least
four, a centre displacement at most two pixels, width within the permitted bounds,
and at least $50\%$ improvement over a plane-only fit in the central $7\times7$
region. These criteria restrict the estimates to isolated, sufficiently bright
point-like signatures; they do not characterise every target in a dataset.

\begin{table}[htbp]
\centering\small
\caption{Fitted PSF widths from \code{calibration/psf-fits.json}. Confidence intervals
are bootstrap intervals for the median. The synthetic comparator is excluded from
the real-data count.}
\label{tab:psf-calibration}
\begin{tabular}{@{}lrrrr@{}}
\toprule
dataset & fits & median $\sigma$ (px) & $95\%$ CI (px) & $p_{10}$-$p_{90}$ (px) \\
\midrule
NUAA-SIRST & 54 & 0.976 & [0.943, 1.035] & [0.730, 1.422] \\
IRSTD-1k & 136 & 0.988 & [0.947, 1.011] & [0.756, 1.443] \\
IRDST-real & 1,452 & 1.111 & [1.098, 1.125] & [0.934, 1.449] \\
NUDT-SIRST (synthetic) & 412 & 1.109 & [1.102, 1.116] & [0.724, 1.198] \\
 
\bottomrule
\end{tabular}
\end{table}

The three distinct real datasets contribute $1{,}642$ accepted fits. The complete
artefact additionally contains $412$ synthetic NUDT-SIRST fits and $54$ fits from
SIRST-v2, which reuses NUAA-SIRST imagery. These entries are not independent real
samples. IRDST-real's median interval is disjoint from the other two real intervals;
NUAA-SIRST and IRSTD-1k overlap. We retain dataset-specific presets and sample width
continuously over the declared $0.7$-$1.5$\,px range.

The distribution shape also differs. In NUDT-SIRST, $47.6\%$ of fitted widths occupy
one $0.1$\,px bin, with excess kurtosis $23.1$. The measured real distributions have
excess kurtosis $0.5$-$2.5$. This is evidence of a signature in this synthetic
comparator, rather than a general test proving that synthetic and real imagery are
always separable.

\subsection{Exact duplication}
Hashing decoded pixels across the ten audited sources reduces $21{,}961$ frames to
$12{,}654$ distinct frames, or $42.4\%$ redundancy in that pool. WideIRSTD contains
all $1{,}001$ IRSTD-1k and $1{,}327$ NUDT-SIRST frames, and $422$ of the $427$
NUAA-SIRST frames. The fraction describes the audited pool, not all public IRST data.
In the perceptual-similarity control, the most similar $1\%$ of distinct-frame pairs
score within about $0.007$ of re-encoded copies. Exact content hashes are therefore
used for identity, with a separate near-duplicate screen for evaluation leakage.

\subsection{Clean-plate eligibility and repair}
\label{app:plates}
The swept corpora use $4{,}567$ plates retained from $15{,}614$ candidate frames:
$608$ from IRST640 and $3{,}959$ from the two WideIRSTD releases. Frames with empty
annotations are excluded because an empty file does not establish that the scene is
target-free. Other eligibility checks reject insufficient frame size and duplicate
content. The audit records $5{,}208$ empty-annotation exclusions, $3{,}349$
size exclusions and $1{,}237$ exact duplicates.

Annotated targets are inpainted using standard repair methods
\cite{bertalmio2001navierstokes,telea2004inpaint}. Classical-detector checks pass for
$97.5$-$98.3\%$ of eligible repairs. This is a repair-check rate, whereas the
$29\%$ overall retention rate also includes eligibility losses. Repaired regions
retain about $26\%$ less pixel variance than matched untouched regions. Moving-crop
resampling further reduces the measured high-frequency statistic: the median
output/source ratio is $0.897$ over $120$ plates. Neither check establishes that
inpainting is undetectable. The HD libraries and their larger resampling cost are
described in Appendix~\ref{app:tracking}.

Each frame records its background dataset, source filename and decoded-pixel hash.
Any real test frame used as a plate source must be excluded from transfer evaluation.
Appendix~\ref{app:protocol} reports the hash and near-duplicate screening outcomes.

\FloatBarrier
\section{Comparison with Public Benchmarks}
\label{app:compare}

Main-paper Table~\ref*{tab:comparison} summarises corpus size and target-statistic
medians. Here we provide representative frames, full percentile ranges and annotation
availability. Public values use one profiling implementation and the SCR definition
in Equation~(\ref*{eq:scr}). They can differ from values in the original dataset
papers, particularly when those papers use another contrast formula. Annotation
type remains a separate source of variation (Appendix~\ref{app:rules}).

\begin{figure*}[p]
\centering
\includegraphics[width=\textwidth]{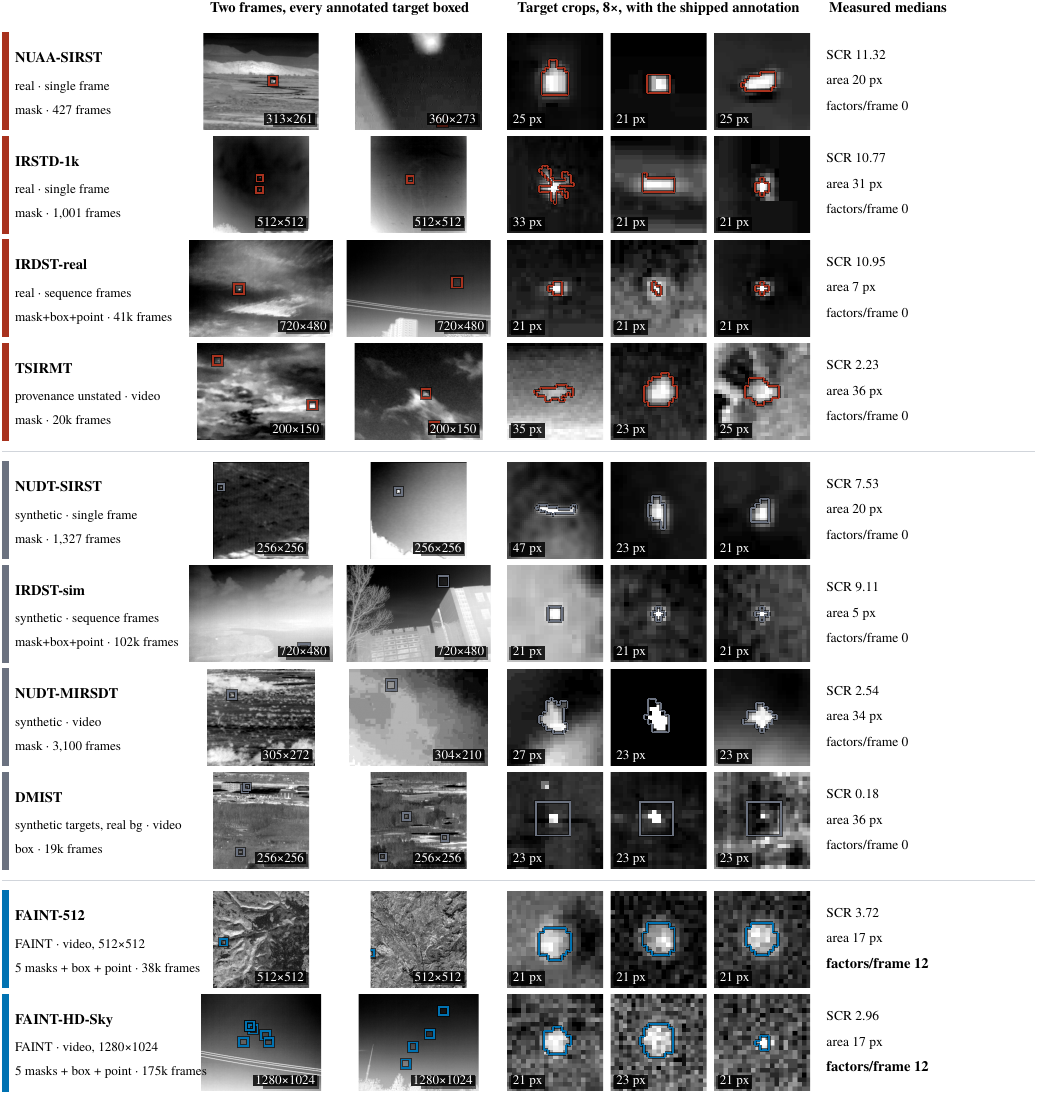}
\caption{\textbf{Eight public datasets and two \faint{} corpora, as each ships.} Per
row: two frames with every annotated target boxed, three target crops enlarged without
smoothing with the supplied mask outline, box or point, and measured median SCR and
target area. Frames and targets are drawn at random with a fixed seed. These small
samples illustrate each dataset rather than establish its full range. Frames are
stretched to their own 1st-99.8th percentile and each crop to its
own; the corner label gives the crop size in source pixels. Colour marks provenance
only: public real data red, existing synthetic sets grey, \faint{} blue. Public
datasets are read through the profiler's own loaders, so each is parsed exactly as it
was measured. \emph{Factors/frame} counts the quantities logged per frame (twelve for
\faint, listed in \cref*{tab:comparison}). TSIRMT does not state whether its targets are
real; it sits with the real sets because its backgrounds are.}
\label{fig:gallery}
\end{figure*}

\paragraph{Image and annotation examples.}
Figure~\ref{fig:gallery} illustrates differences in background, apparent target
extent and annotation style. The measured single-frame medians are generally
brighter than the video medians, consistent with their different curation goals.
The crops also show why a pixel mask, point and fixed box cannot be treated as
equivalent measurement regions. The \faint rows illustrate point and resolved
targets with the same set of annotation conventions.

\begin{figure*}[tbp]
\centering
\includegraphics[width=\textwidth]{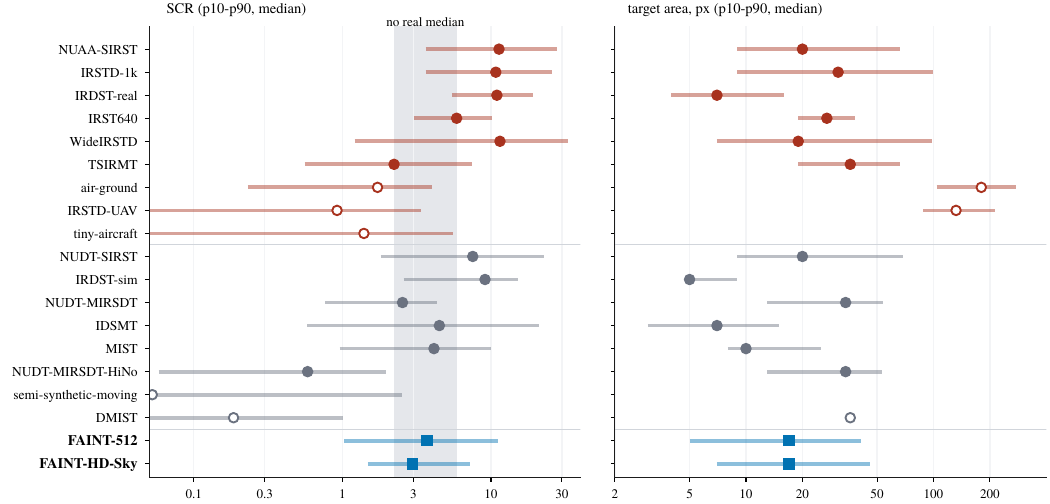}
\caption{\textbf{Contrast and size of every profiled dataset beside \faint.} Bar:
$10$th to $90$th percentile; marker: median. Datasets annotated by box or point are
hollow, because their SCR and area are measured over the box or around the point and
are not comparable with mask-annotated ones (DMIST's fixed boxes give its median of
$0.18$; semi-synthetic-moving's median of $-0.02$ is drawn at the axis edge). Grey band:
the contrast range in which no \emph{real} dataset has its median, from the brightest
real video set ($2.23$, TSIRMT) to the dimmest real single-frame set ($5.87$, IRST640).
Rows from the companion profiler's measurements; \faint{} rows from the same
measurement of the released files.}
\label{fig:distributions}
\end{figure*}

\paragraph{Percentile ranges.}
Figure~\ref{fig:distributions} includes all 21 profiled datasets. Its grey band
marks the $2.23$-$5.87$ interval between the displayed real-video and single-frame
medians. Main-paper Table~1 instead includes the synthetic video comparator
NUDT-MIRSDT at $2.54$, so the main paper states the narrower $2.54$-$5.87$ gap
for those ten listed datasets. Neither interval is empty of individual targets.
Other synthetic datasets also have medians inside it, including MIST ($4.13$) and
IDSMT ($4.49$).

The percentile bars show substantial spread around these medians. \faint-512 spans
SCR $1.03$-$11.14$ and area $5$-$41$\,px between its 10th and 90th percentiles.
\faint-HD-Sky has realised SCR $1.48$-$7.17$ over the same percentile range,
consistent with its greater share of dim requested targets.

\begin{table*}[htbp]
\centering
\footnotesize
\caption{\textbf{What ships beside the image.} Entries for public datasets are from
their released files as held in our collection. \emph{Centre}: whether a target
position is given and at what precision. \emph{Flag}: a declared per-frame
detectability criterion. \emph{Factors}: quantities logged per frame.
\emph{Clean plate}: the background without the target. NUAA-SIRST's two variants are a
coarse and a centroid mask of the same targets; DMIST's boxes have one of two fixed
sizes whatever the target.}
\label{tab:ships}
\setlength{\tabcolsep}{5pt}
\begin{tabular}{@{}lccccccc@{}}
\toprule
 & masks & box & centre & identity & flag & factors & clean plate \\
\midrule
NUAA-SIRST       & 1 (+2 variants) & - & - & - & - & 0 & - \\
IRSTD-1k, NUDT-SIRST, IRST640 & 1 & - & - & - & - & 0 & - \\
IRDST-real, IRDST-sim & 1 & \checkmark & integer & - & - & 0 & - \\
NUDT-MIRSDT, TSIRMT & 1 & - & - & - & - & 0 & - \\
DMIST & - & $6{\times}6$ or $8{\times}8$ & - & - & - & 0 & - \\
\midrule
\faint{} & 4 + soft & \checkmark & sub-pixel & HD only & \checkmark & 12 & \checkmark$^\ast$ \\
\bottomrule
\end{tabular}

\smallskip
{\footnotesize $^\ast$Stored for the validation split and $10\%$ of training; every other
frame's plate and target layer regenerate from its seed.}
\end{table*}

\paragraph{Additional generated records.}
The generator supplies the sub-pixel placement, target-free background, target layer
and applied factors directly from construction. These quantities are not supplied
by the surveyed public releases. The detectability flag applies a stated contrast
criterion and should be interpreted under that criterion. HD corpora additionally
provide persistent identities and amodal and visible maps, with the crossing-related
limitations documented in Appendix~\ref{app:tracking-gt}.

\FloatBarrier
\section{Annotations and Mask Conventions}
\label{app:e6}

This appendix compares supplied annotations with image-derived half-peak regions,
then reports the full convention experiment from Section~7.1 of the main paper.
The image-derived comparison characterises annotation extent; it does not recover
an undocumented annotation procedure with certainty.

\begin{figure*}[tbp]
\centering
\includegraphics[width=\textwidth]{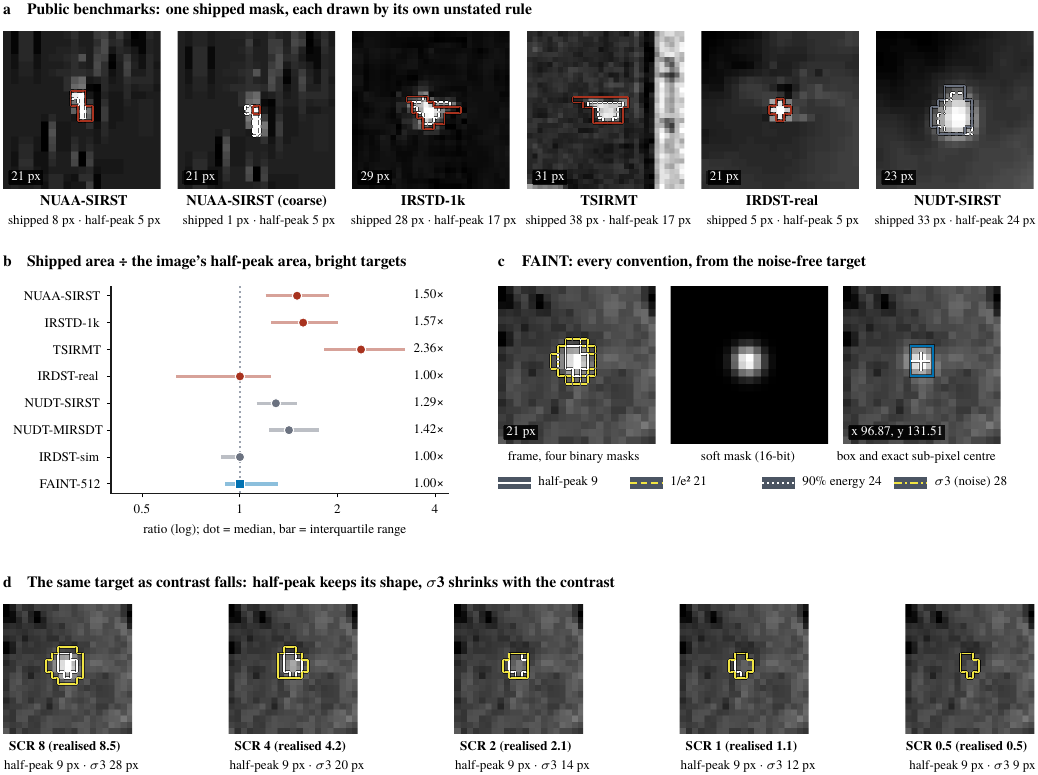}
\caption{\textbf{How masks are drawn.} \textbf{(a)}~One target per public benchmark:
its shipped annotation (solid) against the half-peak region measured from the image
(dashed white). Each is drawn at random among bright targets (peak at least $10$ noise
standard deviations above the local background) whose ratio of shipped to half-peak
area lies within $15\%$ of its dataset's median, illustrating a typical annotation extent.
NUAA-SIRST ships two variants for the same targets; the coarse one is a single pixel.
\textbf{(b)}~That ratio over every measured target (\cref{tab:rules}): median and
interquartile range. \faint's own half-peak masks, measured the same way, are the
control. \textbf{(c)}~One \faint{} target: its four binary conventions, its soft mask
and its box with the exact sub-pixel centre, all written from the noise-free target
layer; the legend gives each binary mask's area in pixels. \textbf{(d)}~The same target
re-rendered at falling contrast with everything else held (one display stretch for all
five crops): the half-peak mask keeps its $9$\,px, the noise-referenced $\sigma3$ mask
shrinks from $28$ to $9$\,px.}
\label{fig:masks}
\end{figure*}

\subsection{Measured annotation extent}
\label{app:rules}

For every annotated target we compare the shipped mask with the target's half-peak
region measured from the image: the connected set of pixels at least halfway from the
local background to the target's peak (background: median of a ring outside the mask
dilated by $3$\,px; noise: $1.4826\times$ the ring's median absolute deviation; peak: the
brightest pixel of the shipped component). Targets whose peak is less than three noise
standard deviations above the background are counted as unmeasurable, because their
half-peak region would be drawn by noise. Up to $3{,}000$ targets per dataset are
measured, in frames drawn at random with a fixed seed
(\code{tools/measure\_annotation\_rules.py}, artefact
\code{calibration/annotation-rules.json}).

\paragraph{Synthetic control.}
\faint's half-peak masks are computed from its noise-free target layer. Applying
the image-based estimator to bright noisy targets gives median area ratio $1.00$
and IoU $0.80$ against those masks. The remaining disagreement reflects noise,
background estimation and discretisation, even when the generating convention is known.

\begin{table*}[tbp]
\centering
\footnotesize
\caption{\textbf{Shipped masks against the image's half-peak region.} \emph{Ratio}:
shipped area divided by half-peak area, median [interquartile range], over all
measured targets. \emph{$>2\times$}: share of targets whose shipped mask is more than
twice the half-peak region. \emph{Bright}: median ratio and IoU over targets at least
$10$ noise standard deviations above the background, where noise has less influence
on the measured region.}
\label{tab:rules}
\begin{tabular}{@{}lrrrrcrrc@{}}
\toprule
dataset & targets & unmeasurable & shipped px & half-peak px & ratio & IoU & $>2\times$ & bright: ratio / IoU \\
\midrule
NUAA-SIRST & 520 & 13 & 21 & 14 & 1.48\,[1.20, 1.89] & 0.67 & 20\% & 1.50 / 0.65 \\
NUAA-SIRST (coarse) & 471 & 62 & 1 & 18 & 0.06\,[0.04, 0.10] & 0.06 & 0\% & 0.07 / 0.07 \\
IRSTD-1k & 1,473 & 19 & 31 & 18 & 1.53\,[1.25, 2.00] & 0.58 & 22\% & 1.57 / 0.58 \\
NUDT-SIRST & 1,690 & 173 & 20 & 17 & 1.29\,[1.12, 1.50] & 0.67 & 9\% & 1.29 / 0.67 \\
IRDST-real & 3,000 & 36 & 7 & 8 & 0.91\,[0.64, 1.25] & 0.69 & 4\% & 1.00 / 0.71 \\
IRDST-sim & 3,000 & 298 & 5 & 6 & 1.00\,[0.88, 1.00] & 0.90 & 0\% & 1.00 / 1.00 \\
TSIRMT & 3,000 & 693 & 38 & 16 & 2.33\,[1.82, 3.22] & 0.39 & 65\% & 2.36 / 0.41 \\
NUDT-MIRSDT & 3,000 & 1,062 & 34 & 23 & 1.45\,[1.23, 1.76] & 0.67 & 14\% & 1.42 / 0.68 \\
\faint-512 (control) & 962 & 161 & 18 & 11 & 1.05\,[0.90, 1.31] & 0.70 & 8\% & 1.00 / 0.80 \\
 
\bottomrule
\end{tabular}
\end{table*}

\paragraph{Differences between benchmarks.}
IRDST-real and IRDST-sim have bright-target median area ratios of $1.00$.
NUAA-SIRST, IRSTD-1k and NUDT-MIRSDT have larger regions, with ratios
$1.42$-$1.57$; NUDT-SIRST gives $1.29$. TSIRMT's bright-target median ratio is
$2.36$ and its bright-target median IoU is $0.41$. Across all measured TSIRMT
targets, $65\%$ of annotations exceed twice the estimated half-peak area.
These statistics demonstrate annotation differences
without establishing that any benchmark follows an exact optical contour. If a
half-peak region is contained in an annotation $2.36$ times its area, their IoU is
approximately $1/2.36=0.42$, even when that smaller region is predicted exactly.

\paragraph{Explicit conventions in \faint.}
All four binary conventions and the soft mask are derived from the same noise-free
target layer (Figure~\ref{fig:masks}c). \code{half\_peak} and \code{e2} are
peak-relative; \code{energy90} is energy-based. For a fixed footprint all three
are invariant to positive amplitude scaling. \code{sigma3} instead uses a noise
reference and can shrink or empty as amplitude falls (Figure~\ref{fig:masks}d).
Reporting multiple conventions exposes the dependence of a score on annotation extent.

\subsection{The convention study in full}

We sample 40 frames from each of 32 sequences, two per contrast-size cell of
\faint-512. After retaining visible targets, $1{,}192$ target-frames remain.
The pairwise masks come from identical noise-free target layers
(\code{calibration/e6-convention.json}). Main-paper Figure~\ref*{fig:convention}
plots the same measurements. The detection check below uses the same frames.

\begin{table}[htbp]
\centering
\small
\caption{Convention disagreement on identical targets. ``Scored a miss'' is the share
of frames where a \emph{pixel-perfect} mask under the first convention falls below the
stated IoU threshold against the second, with no change to the target or prediction.}
\label{tab:e6}
\begin{tabular}{@{}lrrrrr@{}}
\toprule
convention pair & median IoU & $p_{10}$ & $p_{90}$ & miss @0.5 & miss @0.7 \\
\midrule
\code{e2} vs \code{energy90}         & 0.909 & 0.864 & 0.978 & \phantom{0}0.0\% & \phantom{0}0.2\% \\
\code{e2} vs \code{sigma3}           & 0.671 & 0.000 & 0.929 & 34.9\% & 53.7\% \\
\code{energy90} vs \code{sigma3}     & 0.647 & 0.000 & 0.896 & 36.3\% & 56.5\% \\
\code{half\_peak} vs \code{e2}       & 0.429 & 0.333 & 0.488 & \textbf{94.5\%} & 100.0\% \\
\code{half\_peak} vs \code{sigma3}   & 0.412 & 0.000 & 0.750 & 63.8\% & 85.2\% \\
\code{half\_peak} vs \code{energy90} & 0.409 & 0.294 & 0.545 & 72.7\% & 100.0\% \\
\bottomrule
\end{tabular}
\end{table}

\paragraph{Dependence on target size.}
Disagreement grows as targets shrink. For \code{half\_peak} against \code{e2} the median
IoU is $0.482$ at $26$ to $60$\,px, $0.435$ at $10$ to $25$\,px, and $0.375$ at $9$\,px or
below. The reason is arithmetic: a small target has few pixels, so moving a contour
outward by one ring changes a large fraction of its area.

\paragraph{Empty noise-referenced masks.}
\code{sigma3} returns an empty mask for $186$ of the $1{,}192$ visible targets
($15.6\%$), predominantly at low contrast. The other three conventions retain
these targets. A benchmark using only the noise-referenced mask therefore changes
the set of targets included in evaluation as well as their spatial extent.

\paragraph{Detection on the same frames.}
A top-hat detector scored at a false-alarm rate of $10^{-4}$ reaches $P_d=0.138$ against
\code{half\_peak}, \code{e2} and \code{energy90} alike, with $1{,}192$ ground-truth
targets under each. Against \code{sigma3} it reaches $0.164$, but over only $1{,}006$
targets, because the frames where \code{sigma3} is empty contribute none. The higher
score follows from removing dim targets from the denominator. The result separates
pixel-level convention sensitivity from target-level detection under the three
geometric rules that retain all targets.

\FloatBarrier
\section{Data Samples}
\label{app:samples}

The four figures in this appendix illustrate the released \faint-HD-Sky corpus
(\code{synth-irst-v0.5-tracker-hd}: 500 sequences and $175{,}137$ frames at
$1280\times1024$). Samples are drawn with fixed seeds under the eligibility rules
in each caption. These rules determine which conditions are represented; the
figures are illustrative subsets rather than an unbiased summary of the full corpus.
Each figure is rebuilt by one script,
\code{tools/figures/samples\_\{grid,filmstrip,atlas,tracks\}.py}.

Two display conventions hold throughout. Whole frames are stretched to their own
1st-99.8th percentile. Target crops are enlarged nearest-neighbour, so a 3-pixel
target looks like 3 pixels, and share one stretch in units of the local background:
$z = (I - \tilde{\mu}_B)/\sigma_B$, with median $\tilde{\mu}_B$ and standard deviation
$\sigma_B$ taken over the crop's pixels outside a disc around the target, shown from
$z=-3$ (black) to $z=9$ (white). The shared scale preserves relative contrast
between crops. Reported SCR is the realised value measured on
the written frame, $(\mu_T-\mu_B)/\sigma_B$ against a background ring.

\begin{figure*}[p]
\centering
\includegraphics[width=\textwidth]{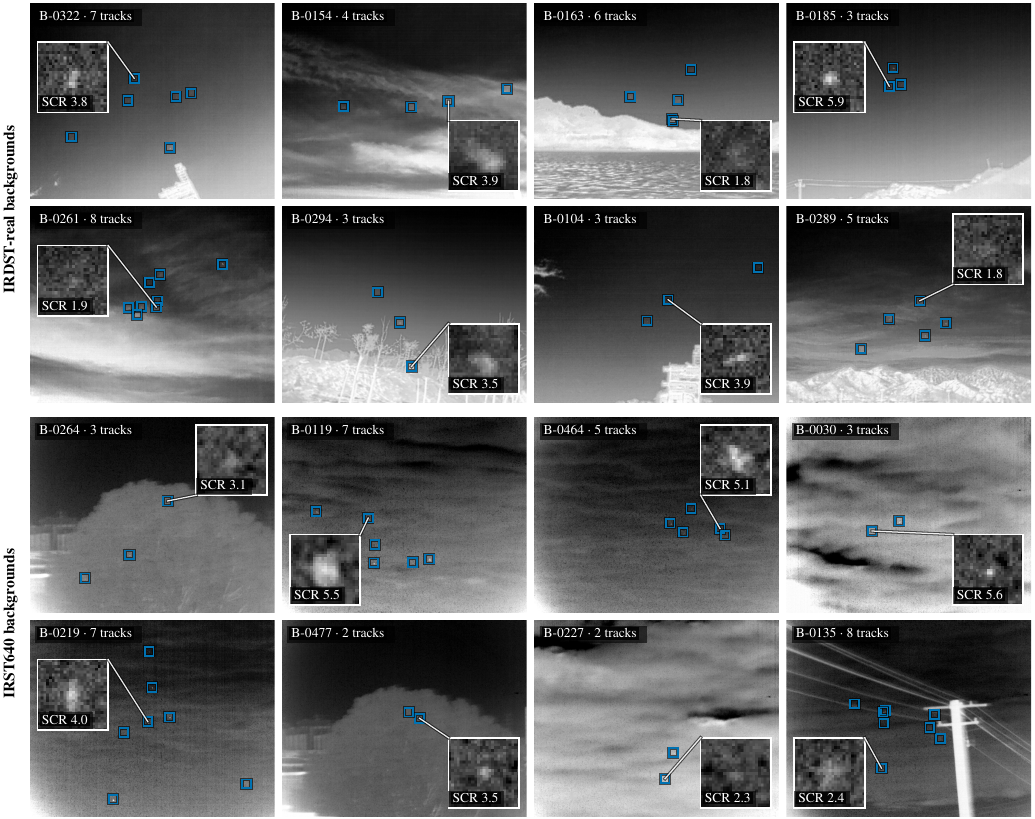}
\caption{\textbf{HD frames and target crops.} Sixteen \faint-HD-Sky frames, two rows
per background source. Blue squares mark targets meeting this figure's inclusion
rule (visible-state, detectable and
unsaturated), drawn far larger than the targets themselves; at this print size one
frame pixel is about $0.03$\,mm. The inset enlarges one marked target about
$15\times$, at the shared crop stretch, with its realised SCR. The tag counts tracks,
including any that are occluded or off frame in this frame and so carry no square.
Sequences and frames are drawn with a fixed seed among frames with at least two
findable targets, and the inset target at random among those at least 80\,px from the
border.}
\label{fig:samples-grid}
\end{figure*}

\begin{figure*}[p]
\centering
\includegraphics[width=\textwidth]{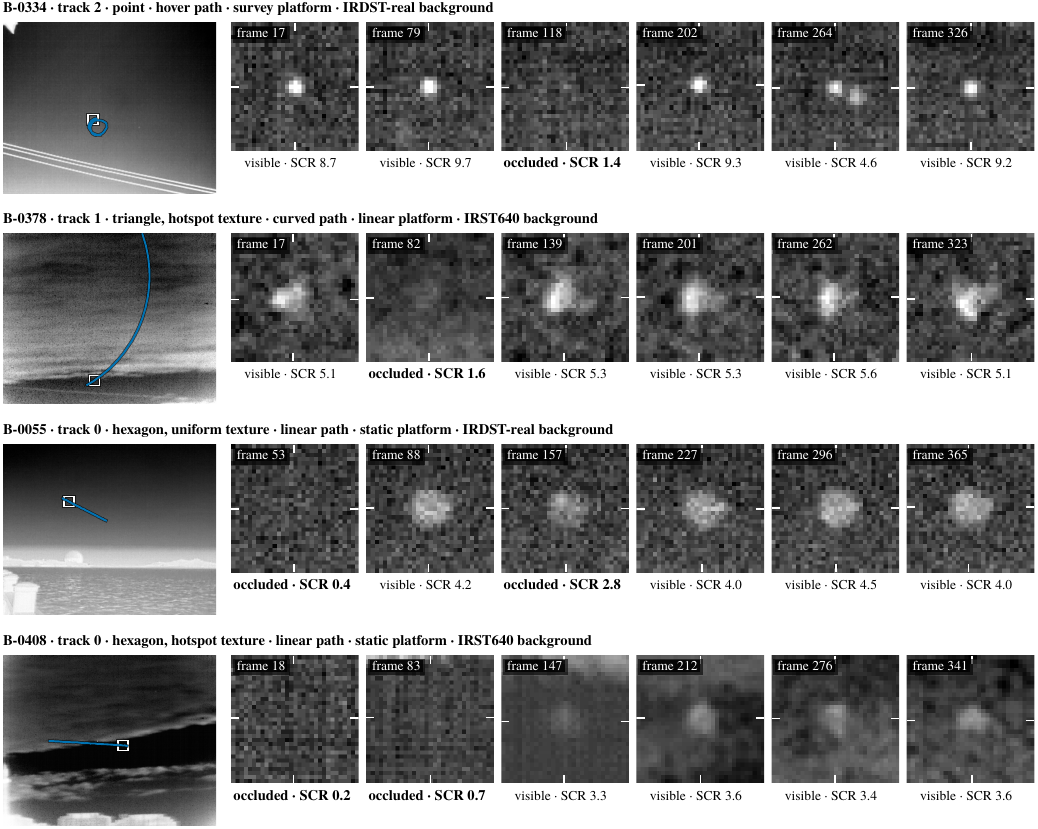}
\caption{\textbf{Motion and signal attenuation through occlusion.} Four targets,
one per row. Left: the
frame of the first crop, with the target's whole image-plane path in blue and its
position in that frame boxed in white. Right: six $31\times31$ crops centred on the
annotated sub-pixel position (the edge ticks point at it), spread over the track and
always including its deepest occlusion, each labelled with the state and realised SCR
the annotation records for that frame. Crops share one stretch, so an occluded target
is fainter rather than rescaled. Rows are drawn with a fixed seed among tracks with at
least three occluded frames and a median visible SCR of at least 3, so that the dimming
is visible; dim targets appear in \cref{fig:samples-grid,fig:samples-atlas}.}
\label{fig:samples-filmstrip}
\end{figure*}

\begin{figure*}[p]
\centering
\includegraphics[width=\textwidth]{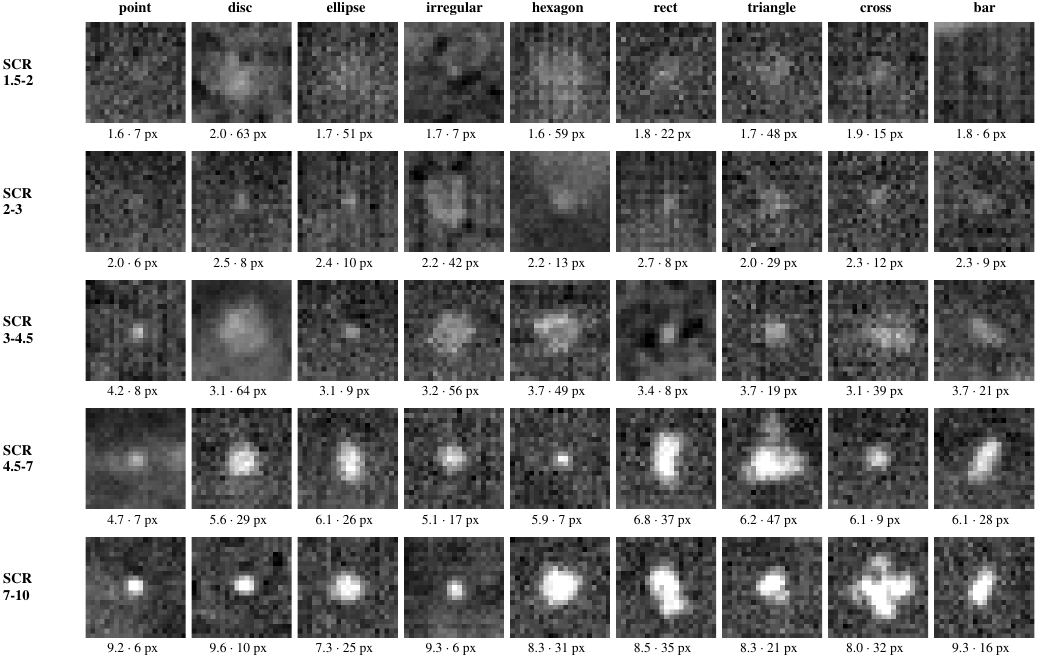}
\caption{\textbf{Examples across shape and contrast.} One target per cell, by source
shape (columns) and realised-SCR band (rows; the bands of \cref{fig:tracking}). Reading
down a column changes contrast band; reading across a row changes source kind.
Cells contain different targets, so this atlas does not establish factor independence
with all other settings held fixed. Each crop is $21\times21$\,px at the shared
stretch, with realised SCR and half-peak area below. Small source extents approach
the PSF shape, and low contrast further obscures appearance differences. Each cell
is drawn with a fixed seed among targets that are
findable, wholly inside the frame and at least 14\,px from any other target, indexed
on every fourth frame.}
\label{fig:samples-atlas}
\end{figure*}

\begin{figure*}[p]
\centering
\includegraphics[width=\textwidth]{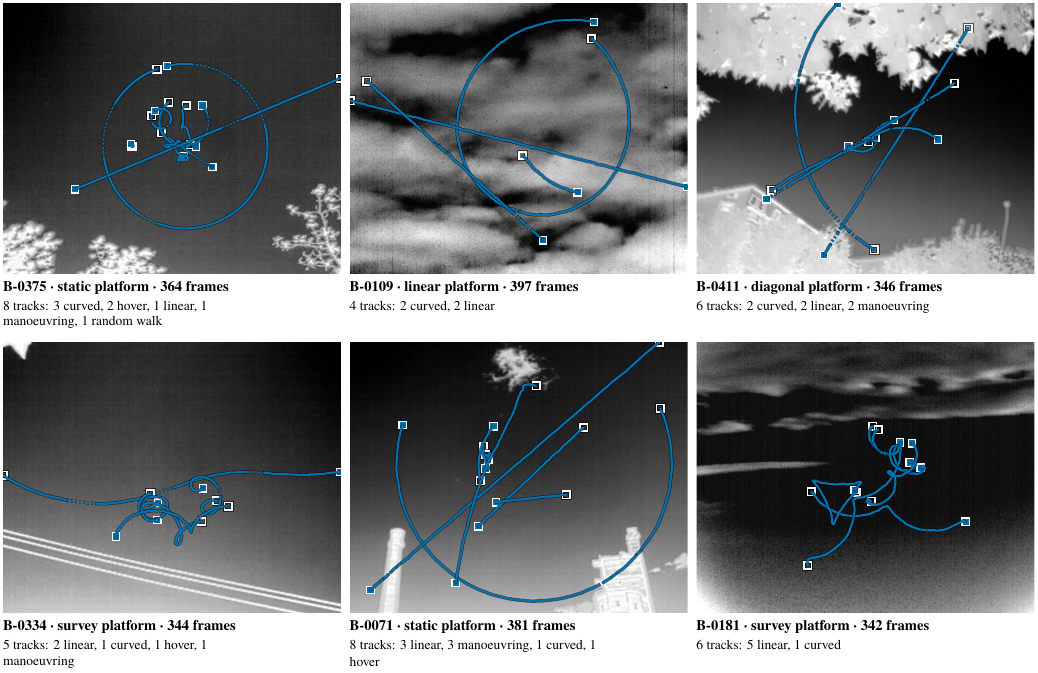}
\caption{\textbf{Target trajectories under different platform modes.} Each tile is a sequence's
first frame with every track drawn from the per-frame annotation in image coordinates,
so platform motion is included as a tracker sees it: under a survey platform even a
straight path bends. Paths are solid where the target is findable, dotted where it is
occluded or otherwise not findable, and broken where it leaves the frame; a hollow
square marks where a track starts and a filled one where it ends. Below each tile, the
platform mode and the sampled path class of every track. Sequences are drawn with a
fixed seed among those with at least four targets, two each for the static and survey
modes and one each for the linear and diagonal pans.}
\label{fig:samples-tracks}
\end{figure*}

\FloatBarrier
\section{Corpus Specifications and Annotations}
\label{app:corpora}

The five corpora instantiate the generator with different factor settings. This
appendix documents their configurations, annotation semantics and HD construction.
The total of $465{,}474$ frames describes these releases; users can generate further
corpora with the same interface.

\subsection{Release names and configurations}
\label{app:card}
\begin{table}[htbp]
\centering\small
\caption{Corpus names and release directories.}
\label{tab:names}
\begin{tabular}{@{}ll@{}}
\toprule
paper name & release directory \\
\midrule
\faint-256 & \code{synth-irst-v0.3-mixed-256} \\
\faint-512 & \code{synth-irst-v0.3-mixed-512} \\
\faint-Shapes & \code{synth-irst-v0.3-shapes-256} \\
\faint-HD-640 & \code{synth-irst-v0.4-tracker-hd} \\
\faint-HD-Sky & \code{synth-irst-v0.5-tracker-hd} \\
\bottomrule
\end{tabular}
\end{table}

\faint-256 and \faint-512 each contain $128$ sequences of $300$ frames, with one
target per sequence. The $4\times4$ grid combines requested SCR
$\{1.2,3,6,11\}$ with source radius $\{0,1.5,3,4.5\}$\,px, using eight sequences
per cell. \faint-Shapes also contains $38{,}400$ frames and varies source outline
and internal emission pattern. The two HD corpora sample target and sequence
settings, contain two to eight targets per sequence, and share the same sampled
target configuration. Their backgrounds differ.

Each release includes a data card computed from its files. It reports factor
coverage, realised contrast, target sizes and states, background provenance,
annotation fields and measured limitations. Splits are assigned by background plate,
and the validator checks that a plate occurs in only one split.

\subsection{Controllable factors}
\label{app:factors}
\begin{table}[htbp]
\centering\small
\caption{Principal generator controls. Ranges are declared modelling settings,
rather than measurements of physical conditions. Individual releases use the
subsets specified in their configurations. The 12 factor categories in main-paper
Table~1 group these settings with derived relative speed and detectability.}
\label{tab:factors}
\begin{tabularx}{\linewidth}{@{}llX@{}}
\toprule
group & setting & meaning / declared range \\
\midrule
Signature & requested SCR & local contrast; typical sweep $0.5$-$20$ \\
 & $r_{\mathrm{src}}$ & source extent in output pixels, $0$-$6$; zero denotes a point \\
 & $\sigma_{\mathrm{PSF}}$ & optical width, $0.7$-$1.5$\,px \\
 & source kind & point plus eight resolved outlines \\
 & texture & uniform, core, limb, hotspot, gradient or speckle \\
Brightness & occlusion depth & fractional attenuation, $0$-$1$ \\
 & scintillation & correlated amplitude variation, RMS $0$-$0.4$ \\
 & aspect swing & optional periodic amplitude variation \\
Platform & mode / heading & static, linear, diagonal or survey; heading $0$-$360^\circ$ \\
 & drift / jitter & image translation and correlated gimbal motion \\
Sensor & temporal / fixed pattern & independent temporal noise and persistent row/column offsets \\
 & gain / defects & non-uniformity, stuck and hot pixels \\
 & blur / bit depth / AGC & exposure fraction, quantisation and optional gain control \\
\bottomrule
\end{tabularx}
\end{table}

\subsection{Spatial annotations}
\label{app:annotations}
Every frame has four binary mask conventions and a 16-bit soft mask, defined in
Appendix~\ref{app:masks}. HD releases add two 16-bit identity maps. Table~\ref{tab:annotations}
summarises their use; the mask-convention experiment in Appendix~\ref{app:e6}
quantifies how changing a rule changes evaluation.

\begin{table}[htbp]
\centering\small
\caption{Spatial representations. Binary conventions describe different extents of
the same rendered target. Identity maps are additional HD annotations.}
\label{tab:annotations}
\begin{tabularx}{\linewidth}{@{}lp{2cm}X@{}}
\toprule
representation & storage & interpretation \\
\midrule
\code{half\_peak} & binary & pixels at least half the target peak; tight segmentation \\
\code{e2} & binary & pixels at least $e^{-2}$ of the peak; wider segmentation \\
\code{energy90} & binary & smallest set containing $90\%$ of captured energy \\
\code{sigma3} & binary & contribution at least three noise standard deviations; can be empty \\
\code{soft} & 16-bit & peak-normalised footprint; graded spatial supervision \\
\code{instance} & 16-bit & amodal half-peak identity map; value $k+1$ denotes track $k$ \\
\code{instance\_visible} & 16-bit & identity map restricted to targets flagged detectable \\
\bottomrule
\end{tabularx}
\end{table}

For a fixed footprint, positive amplitude scaling leaves \code{half\_peak},
\code{e2} and \code{energy90} unchanged. \code{sigma3} can shrink as the target
fades. It is useful for studying a declared noise threshold, but using it as the
only presence annotation removes dim targets from the ground-truth denominator.
Soft-mask values describe the analytic footprint under the model; they are neither
object-occupancy fractions nor empirical probabilities of detection.

\subsection{Per-target and contextual records}
\begin{table}[htbp]
\centering\small
\caption{Principal per-target fields. Positions and settings come from the render;
realised contrast is measured after sensor effects and quantisation.}
\label{tab:fields}
\begin{tabularx}{\linewidth}{@{}p{5.3cm}X@{}}
\toprule
field & meaning \\
\midrule
\code{x}, \code{y}; \code{x\_scene}, \code{y\_scene} & sub-pixel image and scene coordinates \\
\code{vx}, \code{vy}, \code{speed}; \code{v\_ratio} & image velocity and speed relative to platform-induced background motion \\
\code{scr\_requested}, \code{scr\_realised} & full-brightness request and final-image measurement \\
\code{psnr\_realised} & peak SNR under Equation~\eqref{eqa:scr} \\
\code{amplitude\_dn}, \code{amplitude\_nominal\_dn} & amplitude after and before brightness modulation \\
\code{src\_kind}, \code{r\_src}, \code{texture}, \code{sigma\_psf} & source appearance and optical settings \\
\code{intensity\_factor} & multiplier applied to the nominal amplitude \\
\code{state}, \code{detectable}, \code{saturated} & visibility state, threshold-based flag and clipping status \\
\code{bbox\_*}, \code{area\_*} & box and area for each mask convention \\
\code{amplitude\_source} (HD) & direct solve, carried amplitude or nearby-site fallback \\
\bottomrule
\end{tabularx}
\end{table}

The \code{detectable} flag is an operational criterion, not a bound on what any
possible detector could recover. The default realised-SCR floor is $0.5$. During
occlusion, requested SCR multiplied by the intensity factor must also clear that
floor, preventing a noise fluctuation alone from qualifying a strongly attenuated
target. State and detectability are separate: a partially occluded target can remain
detectable. Users can retain these frames for tracking or select a declared
detectability subset, and should report that choice.

Each frame also contains the factor vector and background provenance, including
source dataset, filename, hash and platform transform. These records support
post-hoc selection by contrast, size, motion or noise. Factor records permit such
conditioning; they do not by themselves make an observational subset causal.
Matched rerendering is needed when other factors must be held fixed.

\subsection{HD construction and its limits}
\label{app:tracking}
\subsubsection{Background magnification}
\label{app:tracking-magnification}
Available source frames cannot supply a native $1280\times1024$ crop over the
required path. The generator chooses the smallest permitted magnification that
contains that path, with $3\%$ slack. Magnification is composed with crop, roll and
jitter in one affine resampling operation. Target positions and PSF widths remain
in output pixels, and the realised plate scale is recorded per frame.

\begin{table}[htbp]
\centering\small
\caption{Measured background structure over 80 plates per source. The profiler
resamples to a common $256$ grid; the last column instead measures an unresampled
$256^2$ crop and divides by source structure. The normalised statistic changes
little while output-pixel structure falls substantially.}
\label{tab:magnification}
\begin{tabular}{@{}lrrr@{}}
\toprule
source & scale & profiler high-frequency share & pixel-scale ratio \\
\midrule
IRST640 & 1.00 & 0.0070 & 0.82 \\
 & 1.50 & 0.0075 & 0.68 \\
 & 2.06 & 0.0077 & 0.24 \\
 & 2.50 & 0.0078 & 0.04 \\
\addlinespace
WideIRSTD ($1024^2$) & 1.00 & 0.0431 & 0.91 \\
 & 1.25 & 0.0438 & 0.67 \\
 & 1.50 & 0.0440 & 0.46 \\
 & 2.00 & 0.0443 & 0.14 \\
\bottomrule
\end{tabular}
\end{table}

At scales $2.06$-$2.50$, the IRST640 test loses $76$-$96\%$ of pixel-scale
structure. Adding sensor noise does not restore scene edges. This softening can
make clutter-induced false alarms optimistic relative to native-resolution footage.
The table measures the resampling effect; it does not quantify that downstream
false-alarm bias. Native-resolution backgrounds would be needed to remove the
underlying limitation.

\subsubsection{Source domain and sky balancing}
\label{app:tracking-domain}
A size filter also changes source content. Selecting WideIRSTD frames above
$640$\,px produced $2{,}322$ plates; all 40 randomly inspected plates were satellite
imagery. Their high-frequency shares were $0.031$ and $0.072$ in the two source
releases, with $73\%$ and $88\%$ of plates above the surveyed real-reference band
$0.0014$-$0.0150$. The terrestrial members of that pool are smaller and were excluded
by the size filter. We therefore also built an air/ground library using IRDST-real
surveillance frames, accepting additional magnification to obtain the intended domain.

\label{app:tracking-sky}
The air/ground pool is balanced by brightness and texture terciles of the upper
third of each plate. A cap of 300 plates per cell reduces domination by dark smooth
sky. These descriptors are proxies: a tree reaching into the upper third can be
classified as texture, so the cells should not be read as semantic weather labels.

\begin{table}[htbp]
\centering\small
\caption{Plate counts before and after the per-cell cap.}
\label{tab:skybalance}
\begin{tabular}{@{}lccc@{}}
\toprule
brightness & smooth & textured & structured \\
\midrule
dark & $568\to300$ & $306\to300$ & $132\to132$ \\
middle & $296\to296$ & $385\to300$ & $354\to300$ \\
bright & $142\to142$ & $344\to300$ & $520\to300$ \\
\bottomrule
\end{tabular}
\end{table}

\subsubsection{Tracking ground truth}
\label{app:tracking-gt}
The amodal map retains each in-frame target's full half-peak extent through
occlusion. The visible map includes only targets meeting the declared detectability
criterion. A target leaving the frame keeps its continuous state record and identity,
with \code{off\_frame} status and zero visibility. MOTChallenge exports provide
boxes and identities; their indexing conventions are specified in the release card.

Raster identity maps assign each pixel to one target. At crossings, one target can
therefore lose all its identity pixels while its position and box remain recorded.
In the sampled release audit, this occurs in six of $21{,}416$ target-frames for
\faint-HD-640 and four of $21{,}413$ for \faint-HD-Sky. A subsequent placement-order
fix addresses this case, but the reported corpora predate it. No regenerated corpus
or results from that change are used in this paper.

\subsubsection{The two HD corpora}
\label{app:tracking-corpora}
\begin{table}[htbp]
\centering\small
\caption{HD corpora. Sampled target settings are shared; background libraries differ.}
\label{tab:hd-corpora}
\begin{tabular}{@{}lrr@{}}
\toprule
 & \faint-HD-640 & \faint-HD-Sky \\
\midrule
plate library & 1,018 IRST640 & 2,370 air/ground, balanced \\
magnification & $2.06$-$2.47\times$ & $1.43$-$2.50\times$ \\
saturated target-frames & 43,386 & 23,987 \\
visible-state target-frames & 751,496 & 770,994 \\
sequences / frames / tracks & \multicolumn{2}{c}{500 / 175,137 / 2,591 each} \\
occlusion runs / exits & \multicolumn{2}{c}{2,903 / 433 each} \\
\bottomrule
\end{tabular}
\end{table}

In each corpus, $65.5\%$ of tracks request SCR below four. For \faint-HD-Sky,
realised peak SNR has median $4.85$ and $p_{10}$-$p_{90}$ interval $2.78$-$10.19$;
half-peak area has median $17$\,px. Box long sides lie within $2$-$9$\,px for
$96.3\%$ of measured target-frames; some faster targets produce longer blur
streaks. Realised speeds extend to $23.8$\,px/frame. All nine source kinds, six
textures and five path classes appear, and no track lacks its per-frame state record.
Realised contrast and clipping can differ between the corpora because backgrounds differ.

\subsection{Appearance catalogue}
\label{app:gallery}
\begin{figure}[htbp]
\centering
\includegraphics[width=\linewidth]{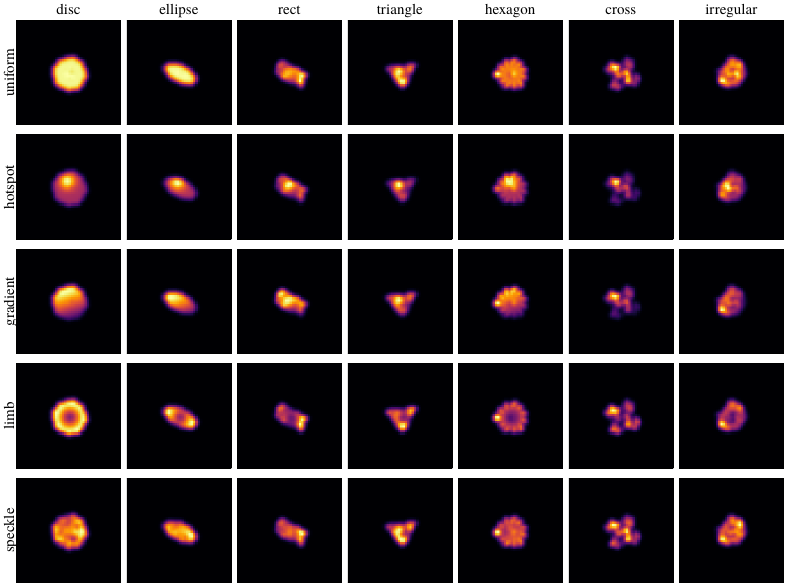}
\caption{Seven resolved source outlines (columns) and five emission patterns (rows)
at equal source radius and total energy. The full catalogue also includes the core
pattern and bar outline; bar examples appear in Figure~\ref{fig:samples-atlas}.
Weighted quadrature produces each pattern
before PSF convolution. The tested $48$ combinations conserve energy to
$1.6\times10^{-6}$; peak-relative mask areas can still vary.}
\label{fig:shapes}
\end{figure}

Eight resolved outlines supplement the point source: disc, ellipse, rectangle, bar,
triangle, hexagon, cross and irregular. Each resolved outline supports six emission
patterns (Table~\ref{tab:factors}). Figure~\ref{fig:shapes} illustrates the resolved
combinations. These patterns model apparent spatial variation rather than material
temperature or emissivity calibrated from radiometric observations.

\subsection{Target scale and crop geometry}
\label{app:scale}
An absolute area criterion ($\le81$\,px) and a relative criterion
($\le0.15\%$ of frame area) answer different questions. The validator reports both.
The swept source-size levels satisfy both at $256^2$ and $512^2$. An earlier
$128^2$ configuration failed the relative criterion at the two largest levels.
These statements concern the swept configurations, rather than every individual
motion-blurred target in the HD corpora.

\label{app:budget}
For a translational crop, a nominal one-axis coverage budget is
\begin{equation}
P\ge W+2(\lceil\varrho\rceil+1)+\rho(N-1),
\label{eq:budget}
\end{equation}
where $P$ is plate size, $W$ output-window size, $\rho$ drift per frame, $N$
sequence length, and $\varrho$ jitter RMS. This budget explains why long sequences
use lower drift. It is not a strict bound on an unbounded Gaussian jitter process;
the planned path and realised transform must also be checked. Bounding total target
travel and centring the path avoids losing targets when sequence length increases.

\FloatBarrier
\section{Validation Details}
\label{app:validation}
\label{app:comparison}

Validation uses saved images and annotations after sensor effects and quantisation.
Control accuracy asks whether requested settings are realised. The distributional
and detector-response comparisons below instead assess agreement with named real
references. Passing these checks does not establish general physical realism.

\subsection{Distributional comparison and full percentiles}
\label{app:tier1}
For synthetic interval $[l_s,u_s]$ and real interval $[l_r,u_r]$, each spanning
$p_{10}$-$p_{90}$, the reported overlap is
\begin{equation}
O=\frac{\max(0,\min(u_s,u_r)-\max(l_s,l_r))}{u_s-l_s}.
\label{eqa:overlap}
\end{equation}
A feature passes the declared check at $O\ge0.5$. Point slices use IRDST-real;
resolved slices use IRSTD-1k. Synthetic areas use half-peak masks, while reference
areas use the datasets' pixel masks. Table~\ref{tab:tier1} gives the percentiles and
sample counts behind main-paper Table~2. Counts refer to measured targets, not
independent samples; consecutive video frames are correlated.

\begin{table}[htbp]
\centering\footnotesize
\setlength{\tabcolsep}{3pt}
\caption{Full target-statistic comparison. Values are median [$p_{10}$, $p_{90}$].
$n_s$ and $n_r$ are synthetic and reference target counts. The \faint-512 resolved
slice uses $r_{\mathrm{src}}=3$; point slices use $r_{\mathrm{src}}=0$.}
\label{tab:tier1}
\begin{tabular}{@{}llrrllr@{}}
\toprule
corpus / slice & feature & $n_s$ & $n_r$ & synthetic & real reference & $O$ \\
\midrule
\faint-512, point & SCR & 9,208 & 406 & 3.72 [0.86, 11.30] & 10.64 [5.25, 18.79] & 0.58 \\
 & peak SNR & 9,208 & 406 & 5.46 [1.57, 14.97] & 15.21 [7.22, 26.74] & 0.58 \\
 & area (px) & 9,208 & 406 & 5.00 [4.00, 6.00] & 6.00 [4.00, 14.00] & 1.00 \\
\addlinespace
\faint-512, resolved & SCR & 9,432 & 629 & 3.80 [1.10, 11.27] & 10.42 [4.06, 24.61] & 0.71 \\
 & peak SNR & 9,432 & 629 & 6.28 [2.70, 15.76] & 18.18 [6.81, 43.57] & 0.69 \\
 & area (px) & 9,432 & 629 & 20.00 [18.00, 21.00] & 37.00 [11.00, 122.20] & 1.00 \\
\addlinespace
\faint-256, point & SCR & 8,244 & 406 & 3.34 [0.99, 10.97] & 10.64 [5.25, 18.79] & 0.57 \\
 & peak SNR & 8,244 & 406 & 4.74 [1.80, 14.37] & 15.21 [7.22, 26.74] & 0.57 \\
 & area (px) & 8,244 & 406 & 5.00 [4.00, 6.00] & 6.00 [4.00, 14.00] & 1.00 \\
\addlinespace
\faint-Shapes, resolved & SCR & 34,133 & 629 & 5.90 [3.70, 7.06] & 10.42 [4.06, 24.61] & 0.89 \\
 & peak SNR & 34,133 & 629 & 8.42 [4.71, 10.28] & 18.18 [6.81, 43.57] & 0.62 \\
 & area (px) & 34,133 & 629 & 20.00 [13.00, 35.00] & 37.00 [11.00, 122.20] & 1.00 \\
\addlinespace
 
\bottomrule
\end{tabular}
\end{table}

All four slices pass the three declared interval checks. The score measures
containment, so a narrow synthetic interval can pass inside a much wider reference
interval. The resolved \faint-512 area interval, $18$-$21$\,px, is contained in the
real $11$-$122$\,px interval. This does not imply equal distributions or equivalent
coverage. The lower synthetic median SCR is intentional: the contrast grid includes
dim conditions absent from the medians of curated single-frame benchmarks. The
reference choice is also consequential: the same point slice has area overlap
$1.00$ with IRDST-real and $0.00$ with IRSTD-1k.

\subsection{Classical detector response}
\label{app:transfer}
We compare top-hat and centre-surround responses within matched SCR bands. For each
image, response is the peak detector output in a radius-$2.5$\,px disc around the
annotated target centre, divided by the $99.9$th percentile of background detector
output outside that region. The same disc is used on both sides. Band assignment
uses SCR measured with each corpus's stated annotation convention. Matching the
response region reduces annotation dependence, although it does not remove that
remaining dependence in the contrast bands.

\begin{table}[htbp]
\centering\small
\caption{Classical detector-response medians in matched contrast bands. The last
column divides the synthetic median by the real median. The compared records are
in \code{calibration/transfer.json}.}
\label{tab:transfer}
\begin{tabular}{@{}llrrr@{}}
\toprule
detector & SCR band & real & synthetic & ratio \\
\midrule
top-hat & $0\le s<3$ & 0.36 & 0.60 & 1.68 \\
 & $3\le s<8$ & 1.85 & 1.16 & 0.63 \\
 & $8\le s<99$ & 4.56 & 2.32 & 0.51 \\
\addlinespace
centre-surround & $0\le s<3$ & 0.29 & 0.41 & 1.43 \\
 & $3\le s<8$ & 1.34 & 1.55 & 1.15 \\
 & $8\le s<99$ & 2.09 & 3.53 & 1.69 \\
\bottomrule
\end{tabular}
\end{table}

Median response ratios range from $0.51$ to $1.69$. Centre-surround responses are
higher on the synthetic side in all three bands; top-hat responses are higher in
the dim band and lower in the other two. These differences quantify a remaining
appearance gap. The experiment does not isolate whether backgrounds, target
profiles or residual annotation differences cause it.

An earlier response measurement used each dataset's native mask as its target
region and produced ratios of $0.24$-$0.38$. Replacing those regions with common
discs substantially changed the result. This sensitivity motivates stating the
region alongside the detector statistic. The learned synthetic-to-real experiments
are reported separately in Appendix~\ref{app:detection}.

\FloatBarrier
\section{Learned-Detector Experiments}
\label{app:detection}

This appendix gives the training and evaluation details for main-paper Sections~7.2
and~7.3, including scene-count controls, optimisation failures, fine-tuning and
individual seed results. Tables are read from the recorded score files. No additional
training, parameter tuning or replacement evaluation was performed for this revision.

\subsection{Single-frame protocol}
\label{app:protocol}
\paragraph{Models and update budget.}
DNANet \cite{li2022dnanet} and MSHNet \cite{liu2024mshnet} use their published
architectures and losses within the BasicIRSTD training loop. MSHNet uses its deep
supervision and five-epoch scale-term warm-up; grey input is repeated across three
channels. Both models share the toolbox's optimiser and schedule, rather than each
paper's original training recipe. Thus the source comparison holds training settings
fixed within each model, while the MSHNet failures below remain specific to this
common protocol.

Each configuration uses $1{,}000$ training frames, $400$ epochs, batch size $16$,
and random $256\times256$ crops. A target-containing crop is selected with
probability $0.5$; augmentation uses flips and transposes. Adam starts at
$5\times10^{-4}$, with tenfold reductions at epochs $200$ and $300$. Seeds are
$1$, $2$ and $3$, except for collapsed MSHNet configurations. Training takes about
$1.5$ hours per run alone on an RTX 6000 Ada, or $4.4$ hours when four runs share
two cards. These are measured runtimes for that setup, not hardware-independent costs.

\paragraph{Training sources.}
\faint{} (all) uses the \faint-512 training split, with its validation split used
for monitoring. The $1{,}000$ frames span 90 training sequences, approximately one
frame in 27. IRDST-sim is sampled at approximately one frame in 82 from its published
training split. NUDT-SIRST's published splits are pooled, then $1{,}000$ frames are
sampled; that dataset is never a test set here.

Three \faint subsets retain the same frame budget: the bright slice selects
requested SCR $\ge8$, the point slice selects $r_{\mathrm{src}}=0$, and the large
slice selects $r_{\mathrm{src}}\ge3$. The bright slice is named
\code{FAINT-curated} in the saved run identifiers. It selects contrast only,
rather than matching the real datasets' full size, scene or appearance distributions.

\paragraph{Scene-count controls.}
The full source uses 85 background plates. The bright, point and large slices use
19, 24 and 43, respectively. Full-range controls restrict the sampled training
sequences to the corresponding counts while retaining $1{,}000$ frames. This
controls the reduction in sequence count but does not pair each subset with exactly
the same backgrounds. The controls therefore support a distribution effect without
isolating all scene-content effects. For context, the IRDST-sim sample contains
298 fine-structure scene groups at correlation threshold $0.7$, and NUDT-SIRST
contains 754-885 groups as that threshold varies from $0.5$ to $0.7$.

\paragraph{Test data and operating point.}
The real test sets are IRSTD-1k, NUAA-SIRST and IRDST-real. Synthetic evaluation uses
every tenth visible frame of the \faint-512 test split: 532 frames from 19
sequences. IRDST-real is evaluated as single frames because its released file order
does not preserve video order. The median target displacement between consecutive
files is $135$\,px, and sequence identifiers are absent. Temporal evaluation instead
uses TSIRMT (Appendix~\ref{app:deeppro}).

Test images use the training source's mean and standard deviation, following the
toolbox default. A predicted connected region detects a target when their centroids
are within three pixels. $P_d$ is the fraction of ground-truth targets detected;
$F_a$ is the fraction of all image pixels belonging to unmatched predicted regions.
Predictions are thresholded at $0.5$. Native-mask mIoU is also recorded, but combines
localisation, segmentation and annotation-extent differences.

The threshold sweep over saved DNANet maps ranges from $0.02$ to $0.9999$. The
nearly binary outputs change $F_a$ by at most about threefold within a source,
while some source pairs remain 30-50 times apart. Thus the evaluated sweep does
not provide a shared $F_a$ operating point for those pairs. We report recall and
false alarms together and avoid a single source ranking when they trade off.

\subsection{Leakage screening}
\paragraph{Plate-source identity.}
Decoded-pixel SHA-256 hashes screen test frames against plate sources. Under the
\faint-512 plate library, no matches occur among 201 IRSTD-1k, 214 NUAA-SIRST or
8,130 IRDST-real test frames. The crop eligibility rule excludes the small
IRSTD-1k and NUAA-SIRST source frames from this library. The smaller \faint-256
window admits some test sources, including nine IRSTD-1k and one IRDST-real frame,
so that corpus is not used for transfer training. \faint-HD-Sky uses IRDST-real
plates but is evaluated only on its own held-out tracking sequences here.

\paragraph{Exact and approximate copies.}
No training source is paired with a test set that it contains. A separate screen
compares each source's $1{,}000$ training frames with all real test frames.
Normalised correlation at $64^2$ proposes candidates at $0.95$: 235 for IRDST-sim,
73 for NUDT-SIRST and none for \faint. Candidate pairs are checked using the
correlation of fine structure at $128^2$ after subtracting a Gaussian blur. None
is confirmed; the maximum candidate score is $0.24$, compared with at least $0.61$
for tested JPEG, resampling and brightness-shift controls (median $0.99$).
This screen provides evidence against the tested reuse modes, rather than a
guarantee that every form of scene overlap is absent.

\subsection{Aggregate single-frame results}
\begin{table}[htbp]
\centering\footnotesize\setlength{\tabcolsep}{3pt}
\caption{DNANet results. $P_d$ is mean $\pm$ sample standard deviation across three
seeds; $F_a$ is the mean. The IRSTD-1k row is a real-data reference. Bright selects
requested SCR $\ge8$; point selects $r_{\mathrm{src}}=0$; large selects
$r_{\mathrm{src}}\ge3$.}
\label{tab:det-dnanet}
\begin{tabular}{@{}lc cc cc cc cc@{}}
\toprule
& & \multicolumn{2}{c}{IRSTD-1k} & \multicolumn{2}{c}{NUAA-SIRST} & \multicolumn{2}{c}{IRDST-real} & \multicolumn{2}{c}{\faint-test} \\
\cmidrule(lr){3-4}\cmidrule(lr){5-6}\cmidrule(lr){7-8}\cmidrule(l){9-10}
source & seeds & $P_d\uparrow$ & $F_a\downarrow$ & $P_d\uparrow$ & $F_a\downarrow$ & $P_d\uparrow$ & $F_a\downarrow$ & $P_d\uparrow$ & $F_a\downarrow$ \\
\midrule
NUDT-SIRST & 3 & 0.63{\scriptsize$\pm$0.09} & 8.9e-05 & 0.63{\scriptsize$\pm$0.08} & 2.6e-04 & 0.33{\scriptsize$\pm$0.10} & 2.3e-04 & 0.12{\scriptsize$\pm$0.05} & 7.5e-05 \\
IRDST-sim & 3 & 0.02{\scriptsize$\pm$0.00} & 1.5e-06 & 0.06{\scriptsize$\pm$0.01} & 9.6e-07 & 0.33{\scriptsize$\pm$0.05} & 9.9e-07 & 0.06{\scriptsize$\pm$0.03} & 6.7e-07 \\
\faint{} (all) & 3 & 0.37{\scriptsize$\pm$0.01} & 2.0e-06 & 0.59{\scriptsize$\pm$0.02} & 2.8e-06 & 0.69{\scriptsize$\pm$0.06} & 2.3e-06 & 0.45{\scriptsize$\pm$0.01} & 3.1e-06 \\
\faint{} bright, SCR $\ge 8$ & 3 & 0.53{\scriptsize$\pm$0.03} & 7.0e-06 & 0.60{\scriptsize$\pm$0.05} & 1.0e-05 & 0.30{\scriptsize$\pm$0.01} & 5.3e-06 & 0.38{\scriptsize$\pm$0.03} & 5.3e-06 \\
\faint{} point, $r_{\mathrm{src}}{=}0$ & 3 & 0.27{\scriptsize$\pm$0.01} & 4.1e-06 & 0.35{\scriptsize$\pm$0.07} & 2.0e-06 & 0.54{\scriptsize$\pm$0.03} & 1.6e-06 & 0.21{\scriptsize$\pm$0.00} & 4.1e-06 \\
\faint{} large, $r_{\mathrm{src}}\ge 3$ & 3 & 0.21{\scriptsize$\pm$0.06} & 2.1e-06 & 0.29{\scriptsize$\pm$0.05} & 3.1e-06 & 0.11{\scriptsize$\pm$0.05} & 1.4e-06 & 0.33{\scriptsize$\pm$0.04} & 6.9e-06 \\
\faint{} (all), 19 scenes & 3 & 0.40{\scriptsize$\pm$0.01} & 3.9e-06 & 0.50{\scriptsize$\pm$0.02} & 4.5e-06 & 0.63{\scriptsize$\pm$0.07} & 1.4e-06 & 0.40{\scriptsize$\pm$0.02} & 9.9e-06 \\
\faint{} (all), 24 scenes & 3 & 0.36{\scriptsize$\pm$0.04} & 3.5e-06 & 0.47{\scriptsize$\pm$0.06} & 3.0e-06 & 0.58{\scriptsize$\pm$0.02} & 1.3e-06 & 0.42{\scriptsize$\pm$0.02} & 9.9e-06 \\
\faint{} (all), 43 scenes & 3 & 0.36{\scriptsize$\pm$0.03} & 2.4e-06 & 0.49{\scriptsize$\pm$0.01} & 2.1e-06 & 0.47{\scriptsize$\pm$0.18} & 7.7e-07 & 0.44{\scriptsize$\pm$0.03} & 5.2e-06 \\
IRSTD-1k (in-domain reference) & 3 & 0.90{\scriptsize$\pm$0.01} & 1.3e-05 & 0.92{\scriptsize$\pm$0.01} & 2.1e-05 & 0.83{\scriptsize$\pm$0.01} & 3.8e-05 & 0.21{\scriptsize$\pm$0.02} & 2.2e-04 \\
 
\bottomrule
\end{tabular}
\end{table}

\begin{table}[htbp]
\centering\footnotesize\setlength{\tabcolsep}{3pt}
\caption{MSHNet under the same protocol. IRDST-sim and the point-only source collapse
in seed 1; seeds 2-3 were held. Those rows document optimisation failures rather
than stable estimates of transfer performance.}
\label{tab:det-mshnet}
\begin{tabular}{@{}lc cc cc cc cc@{}}
\toprule
& & \multicolumn{2}{c}{IRSTD-1k} & \multicolumn{2}{c}{NUAA-SIRST} & \multicolumn{2}{c}{IRDST-real} & \multicolumn{2}{c}{\faint-test} \\
\cmidrule(lr){3-4}\cmidrule(lr){5-6}\cmidrule(lr){7-8}\cmidrule(l){9-10}
source & seeds & $P_d\uparrow$ & $F_a\downarrow$ & $P_d\uparrow$ & $F_a\downarrow$ & $P_d\uparrow$ & $F_a\downarrow$ & $P_d\uparrow$ & $F_a\downarrow$ \\
\midrule
NUDT-SIRST & 3 & 0.71{\scriptsize$\pm$0.01} & 5.2e-05 & 0.76{\scriptsize$\pm$0.02} & 1.1e-04 & 0.52{\scriptsize$\pm$0.17} & 6.3e-05 & 0.16{\scriptsize$\pm$0.01} & 7.8e-05 \\
IRDST-sim & 1 & 0.00 & 0.0e+00 & 0.00 & 0.0e+00 & 0.00 & 0.0e+00 & 0.00 & 0.0e+00 \\
\faint{} (all) & 3 & 0.51{\scriptsize$\pm$0.05} & 8.0e-06 & 0.74{\scriptsize$\pm$0.02} & 1.2e-05 & 0.48{\scriptsize$\pm$0.06} & 1.1e-05 & 0.47{\scriptsize$\pm$0.05} & 1.8e-05 \\
\faint{} bright, SCR $\ge 8$ & 3 & 0.59{\scriptsize$\pm$0.03} & 1.7e-05 & 0.73{\scriptsize$\pm$0.03} & 1.8e-05 & 0.47{\scriptsize$\pm$0.14} & 1.5e-05 & 0.40{\scriptsize$\pm$0.03} & 1.2e-05 \\
\faint{} point, $r_{\mathrm{src}}{=}0$ & 1 & 0.00 & 3.8e-06 & 0.00 & 1.4e-07 & 0.00 & 0.0e+00 & 0.00 & 3.8e-06 \\
IRSTD-1k (in-domain reference) & 1 & 0.91 & 2.1e-05 & 0.90 & 2.5e-05 & 0.86 & 5.2e-05 & 0.22 & 9.8e-05 \\
 
\bottomrule
\end{tabular}
\end{table}

\paragraph{Recall and false-alarm trade-offs.}
NUDT-SIRST gives DNANet the highest recall on IRSTD-1k and NUAA-SIRST ($0.63$ on
each), with false-alarm rates at least an order of magnitude above the \faint
variants. Selecting bright \faint targets raises recall from $0.37$ to $0.53$
on IRSTD-1k and from $0.59$ to $0.60$ on NUAA-SIRST, while increasing false
alarms on both. On IRDST-real, full-range \faint gives recall $0.69$ and the
bright slice $0.30$. These results support source-dependent transfer under the
fixed operating point, rather than universal improvement from a synthetic source.

\paragraph{Subset controls and failures.}
The bright slice exceeds its 19-sequence full-range control in recall on the two
resolved-target tests. The point slice underperforms its 24-sequence control on
all three real tests ($0.27/0.35/0.54$ versus $0.36/0.47/0.58$), and the large
slice also falls below its 43-sequence control. Restricting source size alone is
therefore insufficient in these settings. MSHNet's collapsed IRDST-sim and point
runs show little loss reduction and no target response under the shared Adam
protocol. They do not establish that those sources cannot train MSHNet under
another optimisation recipe.

\subsection{Fine-tuning with real labels}
DNANet uses either random initialisation or \faint{} (all) pre-training from the
same numbered seed. Each fine-tuning arm receives 400 epochs under the single-frame
protocol. The fixed $10\%$ subsets contain 80 of 800 IRSTD-1k training frames or
21 of 213 NUAA-SIRST frames (selection seed 20261027;
\code{calibration/real-subsets.json}). The comparison equalises fine-tuning budgets;
the pre-trained arm has additional prior synthetic training. Full-label arms provide
the corresponding reference at $100\%$ real supervision.

\begin{table}[htbp]
\centering\footnotesize
\caption{Fine-tuning results, mean $\pm$ sample standard deviation over three seeds.
Own-test metrics are $P_d$, $F_a$ and mIoU; the last column gives recall on the
other resolved-target benchmark.}
\label{tab:finetune}
\begin{tabular}{@{}llccccc@{}}
\toprule
real set & training & seeds & $P_d\uparrow$ & $F_a\downarrow$ & mIoU$\uparrow$ & other $P_d$ \\
\midrule
\multirow{4}{*}{IRSTD-1k} & real $10\%$ only & 3 & 0.82{\scriptsize$\pm$0.02} & 1.9e-05 & 0.55{\scriptsize$\pm$0.01} & 0.87{\scriptsize$\pm$0.01} \\
 & \faint{} $\rightarrow$ real $10\%$ & 3 & 0.81{\scriptsize$\pm$0.00} & 1.5e-05 & 0.52{\scriptsize$\pm$0.01} & 0.85{\scriptsize$\pm$0.03} \\
 & real $100\%$ only & 3 & 0.90{\scriptsize$\pm$0.01} & 1.3e-05 & 0.65{\scriptsize$\pm$0.00} & 0.92{\scriptsize$\pm$0.01} \\
 & \faint{} $\rightarrow$ real $100\%$ & 3 & 0.91{\scriptsize$\pm$0.02} & 1.3e-05 & 0.65{\scriptsize$\pm$0.00} & 0.92{\scriptsize$\pm$0.01} \\
\midrule
\multirow{4}{*}{NUAA-SIRST} & real $10\%$ only & 3 & 0.86{\scriptsize$\pm$0.03} & 2.1e-04 & 0.49{\scriptsize$\pm$0.08} & 0.79{\scriptsize$\pm$0.05} \\
 & \faint{} $\rightarrow$ real $10\%$ & 3 & 0.88{\scriptsize$\pm$0.01} & 3.3e-05 & 0.66{\scriptsize$\pm$0.02} & 0.75{\scriptsize$\pm$0.06} \\
 & real $100\%$ only & 3 & 0.95{\scriptsize$\pm$0.01} & 3.9e-05 & 0.73{\scriptsize$\pm$0.01} & 0.86{\scriptsize$\pm$0.00} \\
 & \faint{} $\rightarrow$ real $100\%$ & 3 & 0.95{\scriptsize$\pm$0.01} & 1.9e-05 & 0.76{\scriptsize$\pm$0.01} & 0.89{\scriptsize$\pm$0.01} \\
 
\bottomrule
\end{tabular}
\end{table}

With $10\%$ NUAA-SIRST labels, pre-training raises mean recall from $0.86$ to
$0.88$ and mIoU from $0.49$ to $0.66$, while reducing $F_a$ about sixfold.
On IRSTD-1k, recall and mIoU decrease slightly and false alarms also decrease.
With full labels, IRSTD-1k performance is similar and NUAA-SIRST gains are smaller.
The benefit thus depends on dataset and available real supervision.

\subsection{Qualitative predictions and factor-specific scope}
\begin{figure}[htbp]
\centering
\includegraphics[width=\textwidth]{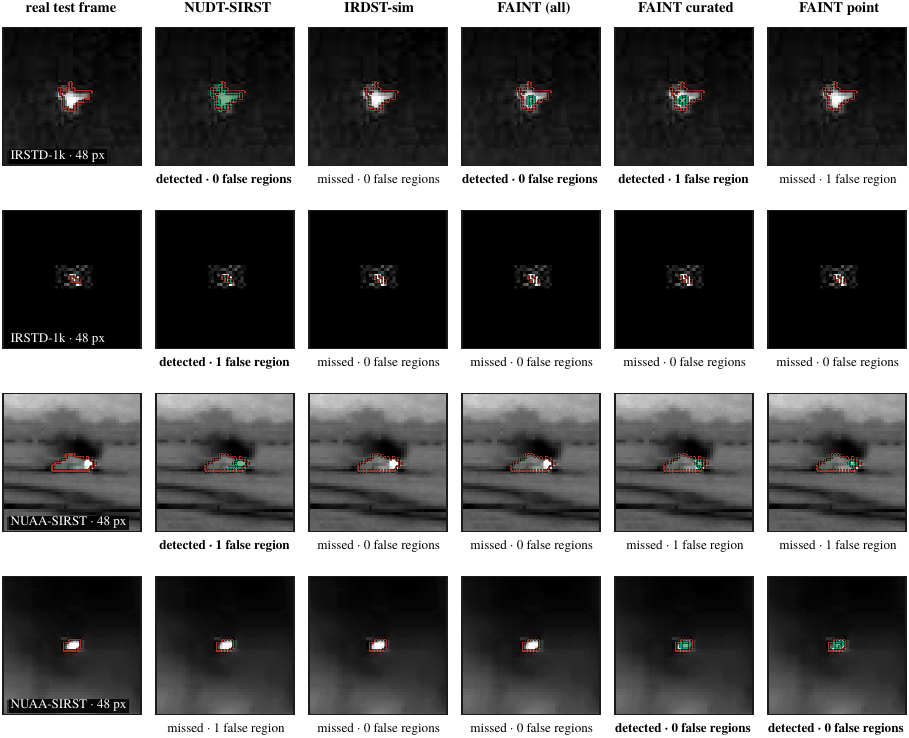}
\caption{Seed-1 DNANet predictions on four real test frames, sampled with seed 0.
Each $48$\,px crop is centred on the first annotated target. The first column shows
the supplied mask; subsequent columns show predictions at threshold $0.5$ and the
mask outline. Labels report three-pixel centroid detection and whole-frame
false-alarm region counts. The figure's ``curated'' source is the bright slice.}
\label{fig:predictions}
\end{figure}

These four examples illustrate the aggregate trade-offs but do not estimate their
frequency. Several \faint-trained predictions cover a bright core inside the
larger supplied real mask. Annotation extent contributes to their lower IoU,
alongside any segmentation and localisation errors. The figure alone cannot
separate those contributions.

\label{app:slices}
The 19 \faint-test sequences cover 11 of 16 contrast-size cells, with one to
three sequences per cell. Conditioning this split on one factor also changes the
sizes and backgrounds represented; sequence-bootstrap intervals can span
$\pm0.3$-$\pm0.5$ in recall. We therefore make no factor-specific causal
detector claim from those observational slices. No completed counterfactual
motion or noise response study is reported here.

\subsection{Temporal detection with DeepPro-Plus}
\label{app:deeppro}
The public 40-frame DeepPro-Plus \cite{li2026deeppro} is trained from scratch
without architectural changes. Both sources use $128\times128$ crops, batch
size four, 200 optimiser steps (800 clips) per epoch and 32 epochs. NUDT-MIRSDT
uses the released $256\times256$ resize; \faint uses the union of visible-instance
masks. Run records retain the upstream commit and hashes of the model, temporal
layer and loss sources.

Evaluation uses the published TSIRMT \code{val\_new} split: 60 sequences and
$6{,}000$ frames at native $200\times150$ resolution. Forty-frame inference
windows overlap at stride 36, and overlapping probabilities are averaged.
Threshold $0.5$ and the metric implementation match the single-frame evaluation.

\begin{table}[htbp]
\centering\small
\caption{DeepPro-Plus on TSIRMT. Aggregate values are mean $\pm$ sample standard
deviation over the three seeds in Table~\ref{tab:temporal-seeds}.}
\label{tab:deeppro}
\begin{tabular}{@{}lccc@{}}
\toprule
source & $P_d\uparrow$ & $F_a\downarrow$ & mIoU$\uparrow$ \\
\midrule
\faint{} & 0.832{\scriptsize$\pm$}0.013 & 0.0114{\scriptsize$\pm$}0.0002 & 0.080{\scriptsize$\pm$}0.002 \\
NUDT-MIRSDT & 0.655{\scriptsize$\pm$}0.073 & 0.2495{\scriptsize$\pm$}0.0381 & 0.009{\scriptsize$\pm$}0.001 \\
 
\bottomrule
\end{tabular}
\end{table}

\faint training gives mean recall $0.832$ versus $0.655$, false-alarm fraction
$0.0114$ versus $0.2495$, and mIoU $0.080$ versus $0.009$. The $21.9$-fold
false-alarm reduction is a ratio of source means. The result is scoped to this
model, source pair and real video split. Earlier batch-one, 100-clip pilot runs
are excluded because they used a different update budget.

\begin{table}[htbp]
\centering\small
\caption{Individual temporal seeds from \code{calibration/temporal-benchmark.json}.}
\label{tab:temporal-seeds}
\begin{tabular}{@{}lrrrr@{}}
\toprule
source & seed & $P_d\uparrow$ & $F_a\downarrow$ & mIoU$\uparrow$ \\
\midrule
\faint & 1 & 0.8179 & 0.01140 & 0.07802 \\
\faint & 2 & 0.8406 & 0.01124 & 0.07846 \\
\faint & 3 & 0.8389 & 0.01155 & 0.08247 \\
\addlinespace
NUDT-MIRSDT & 1 & 0.5776 & 0.29092 & 0.00766 \\
NUDT-MIRSDT & 2 & 0.6629 & 0.24167 & 0.00878 \\
NUDT-MIRSDT & 3 & 0.7231 & 0.21601 & 0.00975 \\
\addlinespace
 
\bottomrule
\end{tabular}
\end{table}

\FloatBarrier
\subsection{Individual single-frame seeds}
Tables~\ref{tab:seeds-dnanet} and~\ref{tab:seeds-mshnet} give every seed contributing
to the aggregate source comparisons. Table~\ref{tab:finetune-seeds} gives the
individual own-test fine-tuning scores. The same frozen records supply the
aggregate tables; the table-generation script checks their means
against \code{calibration/detection-benchmark.json} before writing these rows.

{\footnotesize\setlength{\tabcolsep}{3pt}
\begin{longtable}{@{}lr rr rr rr rr@{}}
\caption{DNANet by seed. Each test set reports $P_d\uparrow$ and $F_a\downarrow$.}
\label{tab:seeds-dnanet}\\
\toprule
& & \multicolumn{2}{c}{IRSTD-1k} & \multicolumn{2}{c}{NUAA-SIRST} & \multicolumn{2}{c}{IRDST-real} & \multicolumn{2}{c}{\faint-test} \\
source & seed & $P_d$ & $F_a$ & $P_d$ & $F_a$ & $P_d$ & $F_a$ & $P_d$ & $F_a$ \\
\midrule\endfirsthead
\multicolumn{10}{l}{Table~\thetable\ continued.}\\
\toprule
source & seed & $P_d$ & $F_a$ & $P_d$ & $F_a$ & $P_d$ & $F_a$ & $P_d$ & $F_a$ \\
\midrule\endhead
\bottomrule\endfoot
NUDT-SIRST & 1 & 0.535 & $5.35\!\times\!10^{-5}$ & 0.544 & $1.52\!\times\!10^{-4}$ & 0.264 & $3.17\!\times\!10^{-5}$ & 0.060 & $1.38\!\times\!10^{-5}$ \\
NUDT-SIRST & 2 & 0.707 & $1.41\!\times\!10^{-4}$ & 0.696 & $3.12\!\times\!10^{-4}$ & 0.444 & $1.04\!\times\!10^{-4}$ & 0.141 & $1.37\!\times\!10^{-4}$ \\
NUDT-SIRST & 3 & 0.646 & $7.32\!\times\!10^{-5}$ & 0.646 & $3.08\!\times\!10^{-4}$ & 0.283 & $5.44\!\times\!10^{-4}$ & 0.145 & $7.30\!\times\!10^{-5}$ \\
\addlinespace
IRDST-sim & 1 & 0.017 & $8.16\!\times\!10^{-7}$ & 0.065 & $3.43\!\times\!10^{-7}$ & 0.350 & $9.19\!\times\!10^{-7}$ & 0.049 & $4.80\!\times\!10^{-7}$ \\
IRDST-sim & 2 & 0.013 & $1.92\!\times\!10^{-6}$ & 0.049 & $1.92\!\times\!10^{-6}$ & 0.271 & $9.94\!\times\!10^{-7}$ & 0.051 & $3.87\!\times\!10^{-7}$ \\
IRDST-sim & 3 & 0.017 & $1.63\!\times\!10^{-6}$ & 0.061 & $6.17\!\times\!10^{-7}$ & 0.358 & $1.06\!\times\!10^{-6}$ & 0.094 & $1.15\!\times\!10^{-6}$ \\
\addlinespace
\faint{} (all) & 1 & 0.370 & $8.92\!\times\!10^{-7}$ & 0.578 & $1.23\!\times\!10^{-6}$ & 0.636 & $2.07\!\times\!10^{-6}$ & 0.440 & $2.90\!\times\!10^{-6}$ \\
\faint{} (all) & 2 & 0.364 & $2.60\!\times\!10^{-6}$ & 0.608 & $3.77\!\times\!10^{-6}$ & 0.676 & $2.43\!\times\!10^{-6}$ & 0.447 & $4.27\!\times\!10^{-6}$ \\
\faint{} (all) & 3 & 0.387 & $2.56\!\times\!10^{-6}$ & 0.593 & $3.29\!\times\!10^{-6}$ & 0.753 & $2.26\!\times\!10^{-6}$ & 0.453 & $1.99\!\times\!10^{-6}$ \\
\addlinespace
\faint{} bright & 1 & 0.545 & $8.94\!\times\!10^{-6}$ & 0.624 & $1.18\!\times\!10^{-5}$ & 0.296 & $7.58\!\times\!10^{-6}$ & 0.415 & $7.51\!\times\!10^{-6}$ \\
\faint{} bright & 2 & 0.545 & $6.72\!\times\!10^{-6}$ & 0.643 & $1.06\!\times\!10^{-5}$ & 0.314 & $4.44\!\times\!10^{-6}$ & 0.376 & $3.12\!\times\!10^{-6}$ \\
\faint{} bright & 3 & 0.498 & $5.47\!\times\!10^{-6}$ & 0.548 & $8.64\!\times\!10^{-6}$ & 0.303 & $3.93\!\times\!10^{-6}$ & 0.352 & $5.38\!\times\!10^{-6}$ \\
\addlinespace
\faint{} point & 1 & 0.259 & $4.38\!\times\!10^{-6}$ & 0.342 & $2.06\!\times\!10^{-6}$ & 0.577 & $1.55\!\times\!10^{-6}$ & 0.209 & $4.59\!\times\!10^{-6}$ \\
\faint{} point & 2 & 0.266 & $3.30\!\times\!10^{-6}$ & 0.278 & $1.72\!\times\!10^{-6}$ & 0.511 & $1.58\!\times\!10^{-6}$ & 0.205 & $2.88\!\times\!10^{-6}$ \\
\faint{} point & 3 & 0.276 & $4.74\!\times\!10^{-6}$ & 0.418 & $2.13\!\times\!10^{-6}$ & 0.537 & $1.62\!\times\!10^{-6}$ & 0.211 & $4.73\!\times\!10^{-6}$ \\
\addlinespace
\faint{} large & 1 & 0.199 & $2.75\!\times\!10^{-6}$ & 0.281 & $2.81\!\times\!10^{-6}$ & 0.102 & $1.97\!\times\!10^{-6}$ & 0.291 & $4.48\!\times\!10^{-6}$ \\
\faint{} large & 2 & 0.152 & $6.64\!\times\!10^{-7}$ & 0.251 & $2.88\!\times\!10^{-6}$ & 0.074 & $7.48\!\times\!10^{-7}$ & 0.363 & $8.04\!\times\!10^{-6}$ \\
\faint{} large & 3 & 0.276 & $2.87\!\times\!10^{-6}$ & 0.346 & $3.70\!\times\!10^{-6}$ & 0.166 & $1.54\!\times\!10^{-6}$ & 0.348 & $8.13\!\times\!10^{-6}$ \\
\addlinespace
\faint{}, 19 scenes & 1 & 0.407 & $3.04\!\times\!10^{-6}$ & 0.479 & $4.39\!\times\!10^{-6}$ & 0.550 & $1.40\!\times\!10^{-6}$ & 0.383 & $8.78\!\times\!10^{-6}$ \\
\faint{}, 19 scenes & 2 & 0.394 & $5.05\!\times\!10^{-6}$ & 0.521 & $2.95\!\times\!10^{-6}$ & 0.657 & $1.50\!\times\!10^{-6}$ & 0.421 & $1.12\!\times\!10^{-5}$ \\
\faint{}, 19 scenes & 3 & 0.401 & $3.66\!\times\!10^{-6}$ & 0.498 & $6.11\!\times\!10^{-6}$ & 0.670 & $1.29\!\times\!10^{-6}$ & 0.400 & $9.77\!\times\!10^{-6}$ \\
\addlinespace
\faint{}, 24 scenes & 1 & 0.323 & $2.64\!\times\!10^{-6}$ & 0.502 & $2.95\!\times\!10^{-6}$ & 0.558 & $1.57\!\times\!10^{-6}$ & 0.410 & $1.05\!\times\!10^{-5}$ \\
\faint{}, 24 scenes & 2 & 0.397 & $3.97\!\times\!10^{-6}$ & 0.506 & $3.77\!\times\!10^{-6}$ & 0.604 & $8.85\!\times\!10^{-7}$ & 0.442 & $1.11\!\times\!10^{-5}$ \\
\faint{}, 24 scenes & 3 & 0.374 & $3.95\!\times\!10^{-6}$ & 0.407 & $2.20\!\times\!10^{-6}$ & 0.590 & $1.53\!\times\!10^{-6}$ & 0.400 & $8.12\!\times\!10^{-6}$ \\
\addlinespace
\faint{}, 43 scenes & 1 & 0.360 & $2.39\!\times\!10^{-6}$ & 0.494 & $2.33\!\times\!10^{-6}$ & 0.299 & $7.34\!\times\!10^{-7}$ & 0.423 & $2.08\!\times\!10^{-6}$ \\
\faint{}, 43 scenes & 2 & 0.387 & $2.75\!\times\!10^{-6}$ & 0.494 & $1.85\!\times\!10^{-6}$ & 0.654 & $9.30\!\times\!10^{-7}$ & 0.476 & $7.08\!\times\!10^{-6}$ \\
\faint{}, 43 scenes & 3 & 0.330 & $2.14\!\times\!10^{-6}$ & 0.483 & $2.20\!\times\!10^{-6}$ & 0.471 & $6.59\!\times\!10^{-7}$ & 0.432 & $6.33\!\times\!10^{-6}$ \\
\addlinespace
IRSTD-1k reference & 1 & 0.899 & $1.55\!\times\!10^{-5}$ & 0.909 & $2.21\!\times\!10^{-5}$ & 0.819 & $3.95\!\times\!10^{-5}$ & 0.233 & $2.76\!\times\!10^{-4}$ \\
IRSTD-1k reference & 2 & 0.912 & $1.42\!\times\!10^{-5}$ & 0.928 & $2.57\!\times\!10^{-5}$ & 0.815 & $3.32\!\times\!10^{-5}$ & 0.218 & $1.68\!\times\!10^{-4}$ \\
IRSTD-1k reference & 3 & 0.902 & $8.22\!\times\!10^{-6}$ & 0.916 & $1.59\!\times\!10^{-5}$ & 0.841 & $4.03\!\times\!10^{-5}$ & 0.192 & $2.05\!\times\!10^{-4}$ \\
\addlinespace
 
\end{longtable}
\begin{longtable}{@{}lr rr rr rr rr@{}}
\caption{MSHNet by seed, with the same test-set order as Table~\ref{tab:seeds-dnanet}.
Single-seed IRDST-sim and point rows are the collapsed runs.}
\label{tab:seeds-mshnet}\\
\toprule
& & \multicolumn{2}{c}{IRSTD-1k} & \multicolumn{2}{c}{NUAA-SIRST} & \multicolumn{2}{c}{IRDST-real} & \multicolumn{2}{c}{\faint-test} \\
source & seed & $P_d$ & $F_a$ & $P_d$ & $F_a$ & $P_d$ & $F_a$ & $P_d$ & $F_a$ \\
\midrule\endfirsthead
\multicolumn{10}{l}{Table~\thetable\ continued.}\\
\toprule
source & seed & $P_d$ & $F_a$ & $P_d$ & $F_a$ & $P_d$ & $F_a$ & $P_d$ & $F_a$ \\
\midrule\endhead
\bottomrule\endfoot
NUDT-SIRST & 1 & 0.717 & $4.20\!\times\!10^{-5}$ & 0.768 & $1.22\!\times\!10^{-4}$ & 0.627 & $9.01\!\times\!10^{-5}$ & 0.171 & $5.59\!\times\!10^{-5}$ \\
NUDT-SIRST & 2 & 0.710 & $6.74\!\times\!10^{-5}$ & 0.734 & $1.22\!\times\!10^{-4}$ & 0.328 & $4.18\!\times\!10^{-5}$ & 0.148 & $8.50\!\times\!10^{-5}$ \\
NUDT-SIRST & 3 & 0.694 & $4.75\!\times\!10^{-5}$ & 0.764 & $7.59\!\times\!10^{-5}$ & 0.602 & $5.85\!\times\!10^{-5}$ & 0.160 & $9.33\!\times\!10^{-5}$ \\
\addlinespace
IRDST-sim & 1 & 0.000 & $0$ & 0.000 & $0$ & 0.000 & $0$ & 0.000 & $0$ \\
\addlinespace
\faint{} (all) & 1 & 0.455 & $1.01\!\times\!10^{-5}$ & 0.719 & $8.99\!\times\!10^{-6}$ & 0.409 & $1.11\!\times\!10^{-5}$ & 0.430 & $2.06\!\times\!10^{-5}$ \\
\faint{} (all) & 2 & 0.542 & $5.47\!\times\!10^{-6}$ & 0.753 & $1.02\!\times\!10^{-5}$ & 0.492 & $1.36\!\times\!10^{-5}$ & 0.455 & $1.68\!\times\!10^{-5}$ \\
\faint{} (all) & 3 & 0.525 & $8.54\!\times\!10^{-6}$ & 0.753 & $1.81\!\times\!10^{-5}$ & 0.530 & $7.11\!\times\!10^{-6}$ & 0.528 & $1.74\!\times\!10^{-5}$ \\
\addlinespace
\faint{} bright & 1 & 0.562 & $8.84\!\times\!10^{-6}$ & 0.703 & $1.73\!\times\!10^{-5}$ & 0.435 & $1.38\!\times\!10^{-5}$ & 0.385 & $9.90\!\times\!10^{-6}$ \\
\faint{} bright & 2 & 0.616 & $2.71\!\times\!10^{-5}$ & 0.711 & $2.17\!\times\!10^{-5}$ & 0.355 & $1.26\!\times\!10^{-5}$ & 0.376 & $1.47\!\times\!10^{-5}$ \\
\faint{} bright & 3 & 0.579 & $1.46\!\times\!10^{-5}$ & 0.764 & $1.63\!\times\!10^{-5}$ & 0.624 & $1.87\!\times\!10^{-5}$ & 0.434 & $1.27\!\times\!10^{-5}$ \\
\addlinespace
\faint{} point & 1 & 0.000 & $3.81\!\times\!10^{-6}$ & 0.000 & $1.37\!\times\!10^{-7}$ & 0.000 & $0$ & 0.000 & $3.81\!\times\!10^{-6}$ \\
\addlinespace
IRSTD-1k reference & 1 & 0.906 & $2.14\!\times\!10^{-5}$ & 0.905 & $2.52\!\times\!10^{-5}$ & 0.863 & $5.22\!\times\!10^{-5}$ & 0.224 & $9.75\!\times\!10^{-5}$ \\
\addlinespace
 
\end{longtable}
\begin{longtable}{@{}llrrrr@{}}
\caption{Fine-tuning by seed on each arm's own real test set. Initialisation is
random or \faint-pre-trained; the percentage gives real-label availability.}
\label{tab:finetune-seeds}\\
\toprule
real test & initialisation / labels & seed & $P_d\uparrow$ & $F_a\downarrow$ & mIoU$\uparrow$ \\
\midrule\endfirsthead
\multicolumn{6}{l}{Table~\thetable\ continued.}\\
\toprule
real test & initialisation / labels & seed & $P_d$ & $F_a$ & mIoU \\
\midrule\endhead
\bottomrule\endfoot
IRSTD-1k & random, $10\%$ & 1 & 0.842 & $2.02\!\times\!10^{-5}$ & 0.556 \\
IRSTD-1k & random, $10\%$ & 2 & 0.798 & $1.47\!\times\!10^{-5}$ & 0.543 \\
IRSTD-1k & random, $10\%$ & 3 & 0.832 & $2.28\!\times\!10^{-5}$ & 0.545 \\
\addlinespace
IRSTD-1k & \faint, $10\%$ & 1 & 0.811 & $1.66\!\times\!10^{-5}$ & 0.517 \\
IRSTD-1k & \faint, $10\%$ & 2 & 0.811 & $1.32\!\times\!10^{-5}$ & 0.535 \\
IRSTD-1k & \faint, $10\%$ & 3 & 0.818 & $1.61\!\times\!10^{-5}$ & 0.519 \\
\addlinespace
IRSTD-1k & random, $100\%$ & 1 & 0.899 & $1.55\!\times\!10^{-5}$ & 0.650 \\
IRSTD-1k & random, $100\%$ & 2 & 0.912 & $1.42\!\times\!10^{-5}$ & 0.657 \\
IRSTD-1k & random, $100\%$ & 3 & 0.902 & $8.22\!\times\!10^{-6}$ & 0.651 \\
\addlinespace
IRSTD-1k & \faint, $100\%$ & 1 & 0.933 & $1.27\!\times\!10^{-5}$ & 0.648 \\
IRSTD-1k & \faint, $100\%$ & 2 & 0.886 & $1.03\!\times\!10^{-5}$ & 0.647 \\
IRSTD-1k & \faint, $100\%$ & 3 & 0.906 & $1.49\!\times\!10^{-5}$ & 0.645 \\
\addlinespace
NUAA-SIRST & random, $10\%$ & 1 & 0.856 & $2.89\!\times\!10^{-4}$ & 0.425 \\
NUAA-SIRST & random, $10\%$ & 2 & 0.844 & $8.53\!\times\!10^{-5}$ & 0.572 \\
NUAA-SIRST & random, $10\%$ & 3 & 0.894 & $2.43\!\times\!10^{-4}$ & 0.466 \\
\addlinespace
NUAA-SIRST & \faint, $10\%$ & 1 & 0.878 & $4.57\!\times\!10^{-5}$ & 0.627 \\
NUAA-SIRST & \faint, $10\%$ & 2 & 0.878 & $2.35\!\times\!10^{-5}$ & 0.665 \\
NUAA-SIRST & \faint, $10\%$ & 3 & 0.890 & $3.05\!\times\!10^{-5}$ & 0.674 \\
\addlinespace
NUAA-SIRST & random, $100\%$ & 1 & 0.954 & $5.65\!\times\!10^{-5}$ & 0.726 \\
NUAA-SIRST & random, $100\%$ & 2 & 0.939 & $3.51\!\times\!10^{-5}$ & 0.727 \\
NUAA-SIRST & random, $100\%$ & 3 & 0.943 & $2.67\!\times\!10^{-5}$ & 0.750 \\
\addlinespace
NUAA-SIRST & \faint, $100\%$ & 1 & 0.958 & $1.87\!\times\!10^{-5}$ & 0.767 \\
NUAA-SIRST & \faint, $100\%$ & 2 & 0.951 & $2.24\!\times\!10^{-5}$ & 0.765 \\
NUAA-SIRST & \faint, $100\%$ & 3 & 0.947 & $1.52\!\times\!10^{-5}$ & 0.750 \\
\addlinespace
 
\end{longtable}}

\FloatBarrier
\section{Tracking Benchmark on \faint-HD-Sky}
\label{app:trackbench}

The released HD annotations support separate tests of association and end-to-end
tracking. We first supply true target positions with controlled detection errors,
then use classical or learned detections on the same held-out sequences. Factor
breakdowns describe associations within this corpus; only the imposed detection
perturbations hold other inputs fixed.

\subsection{Protocol}

\paragraph{Data.} The \faint-HD-Sky test split: $75$ sequences, $26{,}287$ frames at
$1280\times1024$, $381$ tracks of $2$ to $8$ targets per sequence. The detection
threshold of the full pipeline is chosen on the validation split ($75$ sequences) and
then fixed.

\paragraph{Metrics.} HOTA \citep{luiten2021hota}, CLEAR MOT \citep{bernardin2008clear}
and IDF1 \citep{ristani2016mtmc}, computed by TrackEval \citep{luiten2020trackeval}
without changes to the metric code, using a custom input similarity. The distance
$d$ between a ground-truth centre and a tracker centre is mapped to
$S=\max(0,1-d/(6\,\mathrm{px}))$. Centre distance avoids the strong extent
sensitivity of tiny-box IoU: a one-pixel horizontal offset between identical
$3\times3$ boxes reduces IoU to $0.5$. The usual
matching threshold $S\ge0.5$ then means a centre within $3$\,px, the radius $P_d$ uses
in \cref{app:detection}; HOTA averages over $S$ thresholds from $0.05$ to $0.95$, so it
also rewards localisation tighter than $3$\,px. Scored against the \emph{visible} ground
truth (findable targets only) unless stated; against the \emph{amodal} one (every target
in the frame) as well in \cref{tab:tracking}. Our own implementation of the three
metrics, used only for the per-track breakdown TrackEval does not report, matches
TrackEval exactly on randomised sequences (\code{tests/test\_mot\_metrics.py}).

\paragraph{Trackers.} Four, all in image coordinates. \emph{Kalman, centre}: SORT
\citep{bewley2016sort} with a constant-velocity Kalman filter, associating predicted and
detected centres by the Hungarian algorithm within $6$\,px; a track survives $10$
missed frames. \emph{SORT (box IoU)}: the same tracker associating by box IoU $\ge0.3$
with a maximum age of one frame, as published. \emph{ByteTrack-style}: ByteTrack's
two-stage association \citep{zhang2022bytetrack} on the Kalman tracker, matching
high-score detections first and then the remaining tracks against detections down to
half the threshold. \emph{Nearest neighbour}: greedy, within $3$\,px, no motion model.
All report only confirmed tracks (three consecutive hits) in frames where they were
matched.

\paragraph{Detection inputs.} \emph{Perfect}: the true positions of the findable
targets. \emph{Damaged}: the same, damaged one way at a time by a known amount -
Gaussian jitter of $0.5$, $1$ or $2$\,px per axis, random misses at rate $0.1$, $0.2$ or
$0.4$, or $2$, $10$ or $50$ uniform false alarms per frame - and once all three at
their middle setting. \emph{Top-hat}: the classical white top-hat of
\cref{app:transfer} on the full frame, peaks separated by at least $3$\,px; its
threshold ($0.10$ of full scale) maximises the Kalman tracker's HOTA on the validation
split. On the test split it finds $24\%$ of findable targets at $68$ false alarms per
frame. \emph{Learned}: DNANet trained on $1{,}000$ frames of the \faint-HD-Sky training
split under the protocol of \cref{app:protocol}, run on the full $1280\times1024$ frames;
each connected region of its output becomes one scored detection. Its output is nearly
binary, so the validation sweep is flat and the threshold ($0.9$) barely matters. On the
test split it finds $70\%$ of findable targets at $2.8$ false alarms per frame. It is an
in-domain baseline: trained and tested on the same corpus, it says how far a learned
detector gets on this benchmark, not how it would transfer.

\subsection{Results}

\begin{table*}[tbp]
\centering
\footnotesize
\caption{\textbf{Tracking on the \faint-HD-Sky test split.} TrackEval metrics on centre
distance against the visible ground truth; the last column is HOTA against the amodal
ground truth. \emph{Damaged}: true positions with $1$\,px jitter, $20\%$ misses and $10$
false alarms per frame together. Generated from \code{calibration/tracking-benchmark.json}.}
\label{tab:tracking}
\begin{tabular}{@{}llrrrrrrr@{}}
\toprule
detections & tracker & HOTA & DetA & AssA & MOTA & IDF1 & IDSW & HOTA (amodal) \\
\midrule
\multirow{4}{*}{perfect} & Kalman, centre & 0.943 & 0.972 & 0.916 & 0.981 & 0.939 & 145 & 0.921 \\
 & ByteTrack-style & 0.943 & 0.972 & 0.916 & 0.981 & 0.939 & 145 & 0.921 \\
 & SORT (box IoU) & 0.689 & 0.695 & 0.682 & 0.687 & 0.628 & 1,431 & 0.674 \\
 & nearest neighbour & 0.643 & 0.999 & 0.413 & 0.716 & 0.476 & 34,389 & 0.628 \\
\midrule
\multirow{4}{*}{damaged (1\,px, 20\%, 10/frame)} & Kalman, centre & 0.328 & 0.406 & 0.265 & 0.474 & 0.460 & 884 & 0.320 \\
 & ByteTrack-style & 0.328 & 0.406 & 0.265 & 0.474 & 0.460 & 884 & 0.320 \\
 & SORT (box IoU) & 0.049 & 0.112 & 0.021 & 0.075 & 0.041 & 5,174 & 0.048 \\
 & nearest neighbour & 0.063 & 0.200 & 0.020 & -1.773 & 0.026 & 46,560 & 0.062 \\
\midrule
\multirow{4}{*}{top-hat} & Kalman, centre & 0.103 & 0.047 & 0.228 & -2.032 & 0.046 & 1,350 & 0.102 \\
 & ByteTrack-style & 0.099 & 0.035 & 0.281 & -4.900 & 0.038 & 1,603 & 0.098 \\
 & SORT (box IoU) & 0.064 & 0.033 & 0.127 & -1.852 & 0.022 & 1,436 & 0.064 \\
 & nearest neighbour & 0.035 & 0.014 & 0.090 & -14.574 & 0.006 & 10,729 & 0.035 \\
\midrule
\multirow{4}{*}{DNANet} & Kalman, centre & 0.540 & 0.440 & 0.665 & 0.337 & 0.545 & 610 & 0.531 \\
 & ByteTrack-style & 0.540 & 0.440 & 0.665 & 0.337 & 0.545 & 610 & 0.531 \\
 & SORT (box IoU) & 0.398 & 0.359 & 0.442 & 0.240 & 0.341 & 1,773 & 0.391 \\
 & nearest neighbour & 0.328 & 0.392 & 0.278 & -0.133 & 0.219 & 26,189 & 0.323 \\
 
\bottomrule
\end{tabular}
\end{table*}

\begin{figure*}[tbp]
\centering
\includegraphics[width=\textwidth]{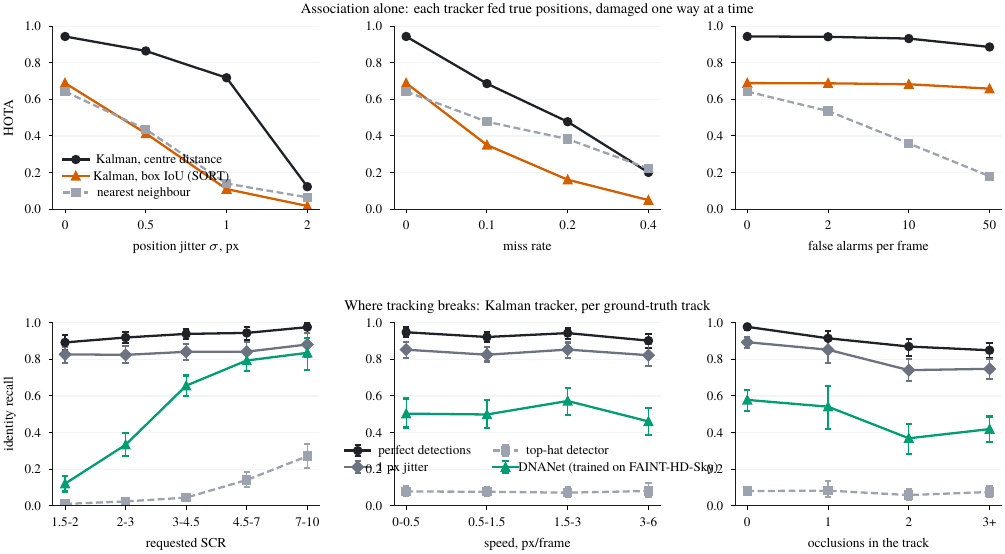}
\caption{\textbf{Tracking sensitivity and per-track summaries.} \textbf{Top:} HOTA of each
tracker fed the true positions of the findable targets, damaged one way at a time.
\textbf{Bottom:} identity recall of the Kalman tracker per ground-truth track (frames
matched to the track's own tracker identity over its findable frames), binned by the
track's requested contrast, its speed and the number of occlusions it went through, for
perfect, jittered, top-hat and learned (DNANet) detections. Bars: $95\%$ bootstrap
intervals over tracks ($381$ in all).}
\label{fig:tracking}
\end{figure*}

\paragraph{Association settings matter for small targets.}
With perfect detections, centre-Kalman reaches HOTA $0.94$ and the SORT-IoU
configuration $0.69$. Small-box overlap changes sharply under pixel-scale motion.
The configurations also differ in matching gate and maximum age, so this comparison
does not isolate association cue alone. It supports adapting and testing those
settings for small targets.

\paragraph{Sensitivity to detection errors.}
Centre-Kalman retains HOTA $0.89$ with 50 independent uniform false alarms per
frame. Its confirmation rule rejects many non-persistent false detections; this
test does not represent persistent scene clutter. It is more sensitive to misses
($0.48$ at a $20\%$ miss rate): the three-hit confirmation rule silences a track after
every missed frame until it is re-confirmed. Jitter costs little up to $1$\,px ($0.72$)
and a great deal at $2$\,px ($0.12$); part of that last loss is the metric, since a
$2$\,px jitter per axis puts many correct detections beyond the $3$\,px match radius.

\paragraph{Detection limits the tested pipelines.}
With the same Kalman tracker, HOTA is $0.10$ on top-hat detections, $0.54$ on the
learned detector's and $0.94$ on perfect ones (\cref{tab:tracking}); the learned
pipeline's association accuracy ($0.67$) is far closer to the perfect one's ($0.92$)
than its detection accuracy ($0.44$ against $0.97$). Per track, the learned pipeline's
identity recall rises from $0.12$ at requested SCR $1.5$-$2$ to $0.83$ at $7$-$10$,
the top-hat's from $0.01$ to $0.27$ (\cref{fig:tracking}, bottom left). With perfect
detections, recall is approximately flat across requested contrast in these bins,
consistent with a detection-related source of the observed contrast dependence.
These are observational groups rather than matched contrast interventions. The
SORT-IoU learned pipeline reaches HOTA $0.40$ against $0.54$ for centre-Kalman.
Speed has a comparatively weak association with recall in the displayed bins.
Occlusion remains associated with lower recall even under perfect detectable-target
inputs: recall falls from $0.98$ on tracks that
were never occluded to $0.85$ on tracks occluded three or more times. The
ByteTrack-style low-score pass raises association accuracy in the top-hat comparison
($0.28$ versus $0.23$), but lowers detection accuracy and gives no HOTA gain.
These results concern the stated implementation, rather than the full official
ByteTrack system.

\paragraph{Amodal and visible evaluation.}
HOTA is lower against amodal ground truth in all reported configurations. The
decrease ranges from $0.001$ to $0.022$; centre-Kalman with perfect detections
falls from $0.943$ to $0.921$. These inputs contain only detectable targets,
and the trackers report matched positions rather than coasting through hidden
intervals. A tracker that
coasted through occlusions would be credited for it only by the amodal ground truth, and
the generated state provides that reference through the hidden interval.

\paragraph{Limits of this benchmark.} The backgrounds are real frames magnified
$1.4$-$2.5\times$, so clutter edges are softer than a native sensor would record and
false-alarm rates are optimistic; the plates are still, so all background motion is
rigid platform motion, which favours global-motion compensation
(\cref{app:tracking}). A tracker's ranking here is therefore evidence about its
association settings and controlled detection errors within this corpus. It does
not predict an absolute score on real video, and observational factor breakdowns
do not isolate individual physical causes.

\FloatBarrier
\section{Findings from Generator Construction}
\label{app:findings}

The following observations explain several design choices and limits. They are
construction measurements, separate from the learned-detector comparisons.

\paragraph{PSF distribution shape can reveal a synthetic signature.}
NUDT-SIRST concentrates $47.6\%$ of fitted widths in a single $0.1$\,px bin,
with excess kurtosis $23.1$, compared with $0.5$-$2.5$ in the three real datasets.
This motivates continuous width sampling. A smooth width distribution alone does
not establish realism in other appearance properties.

\paragraph{Smallness depends on frame area.}
An earlier $128^2$ configuration kept all target areas below $81$\,px, but its
two largest source levels occupied $0.153\%$ and $0.366\%$ of the frame.
They exceeded the relative $0.15\%$ criterion even though the largest target
contained only $64$ pixels. The validator now reports absolute and relative area
together (Appendix~\ref{app:scale}).

\paragraph{Texture affects annotation extent.}
At fixed source extent, changing emission pattern changes the peak and therefore a
peak-relative contour. The recorded appearance sweep gives $67\%$ area spread
under half-peak masks and $11\%$ under energy90. Unit-energy normalisation
preserves total signal, rather than guaranteeing identical binary-mask area.

\paragraph{Resolution normalisation can hide resampling loss.}
In the 80-plate IRST640 test, increasing magnification from $1$ to $2.5$ changes
the profiler's normalised high-frequency share from $0.0070$ to $0.0078$, while
the output-pixel statistic falls to $4\%$ of native structure. A common-grid
descriptor and a pixel-scale descriptor therefore answer different questions
(Appendix~\ref{app:tracking-magnification}). Selecting larger source frames can
also change domain: the size-filtered WideIRSTD sample predominantly contains
satellite scenes, as documented in Appendix~\ref{app:tracking-domain}.

\paragraph{Release-scale checks complement unit tests.}
Several defects appeared only in larger builds: eager plate loading required
$32.2$\,GB, full-frame quadrature made rendering at $512^2$ about $14$ times
slower than at $256^2$, and unchanged motion ranges reduced median in-frame target
coverage from $1.00$ to $0.51$ when sequences grew from 60 to 300 frames.
Target-specific saturation and identity-map ownership also required checks on
written output. The sampled crossing defect remains in the two reported HD corpora
(Appendix~\ref{app:tracking-gt}). These cases motivate validating complete releases
in addition to short synthetic test cases.

\section{Reproducibility}
\label{app:repro}

The code will be released publicly. The release will include the generator, tests,
measurement and experiment scripts, recorded result artefacts, and a guide stating the
external data and dependencies needed for reruns.

Each corpus is specified by its configuration, seed, source plates and generator
version. A recorded cross-environment check compared \faint-512 written under
Python~3.9 and NumPy~2.0 with regeneration under Python~3.14 and NumPy~2.5. All
$247{,}200$ image and mask files across its $128$ sequences decode to identical pixels. The
files are not byte-identical, because PNG encoders differ between library versions, so
we state the guarantee for decoded content.

\begin{table}[htbp]
\centering
\footnotesize
\caption{Evidence records. Scripts are in \code{tools/} unless a path is shown, and
artefacts in \code{calibration/}. Scripts marked $\dagger$ need the public source
datasets, located through the \code{IRSTD\_ROOT} environment variable.}
\label{tab:repro}
\begin{tabular}{@{}p{4.6cm}p{4.2cm}p{4.2cm}@{}}
\toprule
claim & script & artefact \\
\midrule
SCR round trip, bias $<0.7\%$ over $0.5$-$25$ (Sec.~\ref*{sec:control})
  & \code{verify\_p0.py} & console report \\
Same seed, identical pixels and splits (Sec.~\ref*{sec:sensor})
  & \code{tests/test\_determinism.py} & test result \\
PSF width per dataset (Sec.~\ref*{sec:realdata})
  & \code{measure\_psf.py}$^\dagger$ & \code{psf-fits.json} \\
$42.4\%$ duplication; containment (Sec.~\ref*{sec:intro})
  & \code{dedup\_backgrounds.py}$^\dagger$ & \code{dedup-audit.json} \\
Clean-plate yield; inpainting residue (Sec.~\ref*{sec:background})
  & \code{build\_cleanplates.py}$^\dagger$ & \code{cleanplate-audit.json} \\
Agreement per slice (Table~\ref*{tab:realism})
  & \code{validate\_release.py}$^\dagger$ & \code{release-v03-*.json} \\
Public-dataset comparison (Table~\ref*{tab:comparison})
  & \code{compare\_datasets.py}$^\dagger$ & \code{dataset-comparison.json} \\
Classical detector response (Sec.~\ref*{sec:realism})
  & \code{experiment\_transfer.py}$^\dagger$ & \code{transfer.json} \\
Mask-convention study (Sec.~\ref*{sec:convention})
  & \code{experiment\_e6.py} & \code{e6-convention.json} \\
Magnification cost (Sec.~\ref{app:tracking})
  & \code{measure\_magnification.py} & \code{magnification*.json} \\
HD corpus statistics (Sec.~\ref*{sec:corpora})
  & \code{summarise\_tracking.py} & \code{tracker-hd-*-summary.json} \\
Learned-detector results (Sec.~\ref*{sec:transfer}, App.~\ref{app:detection})
  & \code{basicirstd.py}, \code{deeppro\_public.py}
  & \code{detection-benchmark.json}, \code{temporal-benchmark.json} \\
\bottomrule
\end{tabular}
\end{table}

The extra percentile and individual-seed tables use the recorded evidence artefacts.
The guide will distinguish checking saved-score arithmetic from rerunning models
or source-data measurements, and a manifest will record the artefacts' hashes.

\paragraph{Defects caught by verification.}
Table~\ref{tab:defects} records development defects and their measured effects.
The table describes the corresponding corrections; it does not imply that every
earlier corpus was regenerated. The HD identity-map exception remains as stated
in Appendix~\ref{app:tracking-gt}.

\begin{table}[htbp]
\centering
\small
\caption{Defects found by measurement, with their measured effect before and after the
fix.}
\label{tab:defects}
\begin{tabular}{@{}p{5.2cm}p{4.0cm}p{3.9cm}@{}}
\toprule
defect & before & after \\
\midrule
Amplitude solve ignored the target's effect on its background
  & $-4.3\%$ SCR bias at $s=20$ & $-0.04\%$ \\
Solve predicted sensor statistics instead of measuring them
  & SCR shifted $-11\%$, $-19\%$, $-6\%$ (FPN, non-uniformity, hot pixels)
  & within $2\%$ on every sensor sweep \\
High-frequency metric reimplemented with $|\mathrm{FFT}|$ instead of $|\mathrm{FFT}|^2$
  & $\sim100\times$ error, caught by an agreement test & agrees with reference code \\
Motion ratio for a comoving target & read $0.0$ & reads $1.0$ \\
Occlusion labelled frames without dimming pixels
  & occluded frames at full SCR & SCR $2.44$ occluded vs $7.96$ visible at request $8$ \\
Occluded frames forced undetectable
  & $76.5\%$ of occluded target-frames above the floor but labelled unfindable
  & follows realised SCR, gated by expected SCR \\
Splits assigned by sequence
  & one plate on both sides of train/test & splits by plate; validator rejects repeats \\
Saturation flag measured on the frame
  & about four in five flagged frames mislabelled & measured on the target's support \\
Speed range fixed while sequences lengthened
  & median target coverage $0.51$ at $300$ frames & $0.97$-$1.00$ \\
Plate library loaded eagerly & $32.2$\,GB; no sequence written & loaded on demand \\
\bottomrule
\end{tabular}
\end{table}

\FloatBarrier
\section{Scope and Broader Impact}
\label{app:impact}

Infrared small-target detection supports applications such as search and rescue,
wildfire monitoring, wildlife surveys and maritime safety, as well as defence.
\faint provides apparent-image controls and annotations for evaluating detectors;
it does not provide calibrated temperature or radiance. Its background sources
remain subject to their original licences.

The per-frame records make contrast, visibility and annotation choices explicit.
The detectability flag is tied to a declared contrast floor and should not be
interpreted as a universal limit on detection. Validation covers named target
statistics and the reported detector comparisons. Still-image backgrounds omit
independent cloud and scene motion, and HD magnification softens clutter. These
limits should accompany any use of the corpora to draw conclusions about a
deployed sensor.

\end{document}